%% file: main.tex
\documentclass[10pt,twocolumn,letterpaper]{article}

\usepackage[pagenumbers]{cvpr}

\input{preamble}

\definecolor{cvprblue}{rgb}{0.21,0.49,0.74}
\usepackage[breaklinks,colorlinks,allcolors=cvprblue]{hyperref}

\title{ExecWorld: Sim-Ready World Modeling from Embodied Videos \\ via Task-Execution Feedback}

\author{%
  Zikai Wang\quad Zhilu Zhang\footnotemark[1]\quad Zhixiong Ma\quad Hongzhi Zhang\quad Hui Li\quad Wangmeng Zuo\\[3pt]
  Harbin Institute of Technology%
}

\begin{document}

\twocolumn[{%
\renewcommand\twocolumn[1][]{#1}%
\maketitle
\begin{center}
  \includegraphics[width=0.96\textwidth]{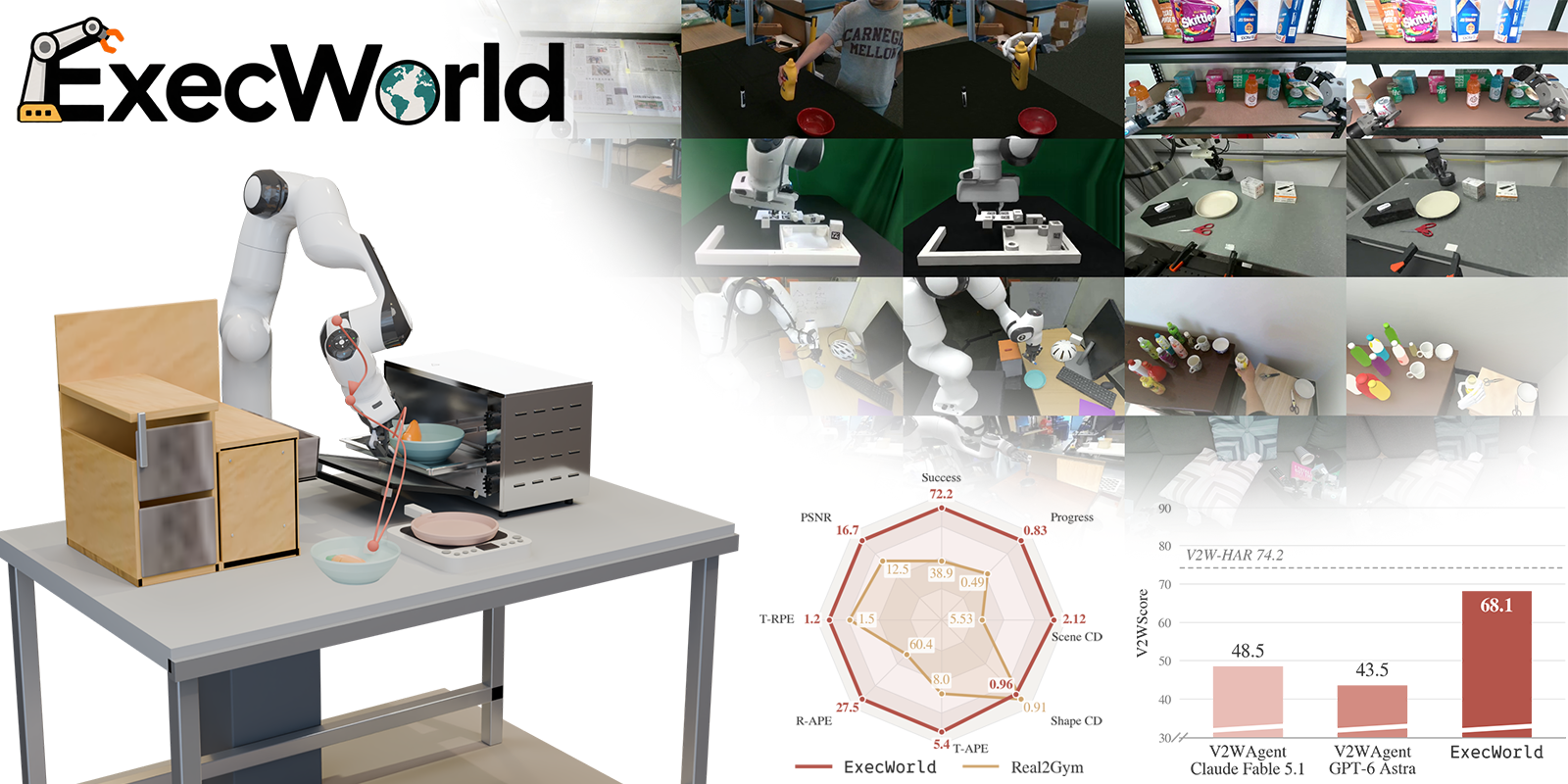}
  \vspace{-2mm}
  \captionof{figure}{%
    \texttt{ExecWorld} is an agentic framework that constructs simulation-ready worlds and executable robot policies from manipulation videos. \textbf{Left:} An example world with physically attributed 3D assets, a configured robot, and a manipulation policy. \textbf{Top right:} Source frames (left) and simulation renderings (right). \textbf{Bottom right:} \texttt{ExecWorld} achieves the highest V2WScore of 68.14 among fully automated methods on Video2World~\cite{tang2026video2world} and outperforms the concurrent agentic work, \ie, Real2Gym~\cite{ren2026real2gym} on subset.
  }
  \label{fig:teaser}
\end{center}
}]

\begingroup
\hypersetup{urlcolor=black}
\renewcommand{\thefootnote}{\fnsymbol{footnote}}
\footnotetext[1]{\,Corresponding author. Email: \href{mailto:cszlzhang@outlook.com}{cszlzhang@outlook.com}}
\endgroup

\input{sec/0_abstract}
\input{sec/1_intro}
\input{sec/2_rel_works}
\input{sec/3_method}

\input{sec/4_experiment_n}
\input{sec/5_conclusion_discussion}
{
    \small

\input{main.bbl}
}

\input{sec/X_suppl}

\end{document}

%% file: preamble.tex
\usepackage{iftex}
\ifXeTeX
  \usepackage[no-math]{fontspec}
  \defaultfontfeatures[texgyretermes,texgyreheros,texgyrecursor]{
    Extension = .otf,
    UprightFont = *-regular, BoldFont = *-bold,
    ItalicFont = *-italic, BoldItalicFont = *-bolditalic
  }
  \DeclareFontFamilySubstitution{TU}{cmtt}{lmtt}
\fi

\usepackage{multirow}
\usepackage{dsfont}
\usepackage{tabularx}

%% file: sec/0_abstract.tex
\begin{abstract}
Multimodal LLM agents offer a promising paradigm for building simulation-ready worlds from embodied manipulation videos via code synthesis. However, existing agents rely primarily on visual checks, ungrounded self-assessments, or coarse execution signals, making it difficult to validate coupled modeling assumptions and pinpoint error sources. We present \texttt{ExecWorld}, an agentic framework that closes the refinement loop through an iterative execute-feedback-refine cycle. By running both demonstrated and probing manipulation tasks in simulation, \texttt{ExecWorld} extracts structured and quantified feedback across visual consistency, physical validity, and task constraints. This multi-level evidence identifies failure causes and guides targeted revisions to both the world representation and its associated policies. Extensive experiments on the Video2World benchmark demonstrate that \texttt{ExecWorld} achieves a state-of-the-art V2WScore of 68.14 and outperforms existing automated agentic baselines, with substantial gains in physical validity and complex manipulation \mbox{success.}~Project:~\href{https://execworld.github.io/}{https://execworld.github.io/}
\end{abstract}

%% file: sec/1_intro.tex
\section{Introduction}
\label{sec:intro}

Scaling robot manipulation requires diverse interaction data and extensive policy evaluation, both of which remain costly to obtain in physical environments~\cite{khazatsky2024droid,li2024evaluating}. Real-to-Sim offers a scalable alternative by transforming real-world manipulation videos from robot and human demonstrations into realistic, task-relevant simulation worlds for data synthesis and policy development~\cite{torne2024reconciling,li2024evaluating,dai2024acdc}.

Early real-to-sim methods largely rely on modular pipelines combining vision foundation models with 3D asset repositories. For example, GRS~\cite{zook2025grs} segments single RGB-D observations, matches objects to pre-existing assets, and generates tasks with a test-suite router, but its reliance on static views and fixed asset libraries limits robustness in open-world scenes. Recent multimodal agents automate real-to-sim via tool orchestration and code synthesis. Agentic Real2Sim~\cite{chen2026agentic} integrates geometry reconstruction, physical inference, and simulator assembly, while NeoWorld-Pro~\cite{he2026neoworld} refines object geometry, articulation, and spatial relations in a physics engine. Pushing closer to task-coupled modeling, concurrent work such as Real2Gym~\cite{ren2026real2gym} reconstructs interactive environments from videos to validate retargeted actions and distill manipulation skills, though it still centers on local visual-geometric alignment and coarse feasibility checks.

However, a simulation-ready world must ultimately support long-horizon robot manipulation, where modeling quality is validated through complete task execution rather than static plausibility. Building such a world involves tightly coupled decisions across scene assets, robot configurations, and manipulation policies, where early choices constrain downstream steps and introduce assumptions that cannot be verified in a single pass. For example, drawer assembly requires multiple components to be inserted in a precise sequence. Assets reconstructed solely from RGB frames and noisy depth may appear valid in isolation yet fail during assembly due to inaccurate relative dimensions, incompatible articulation, or improper friction. Existing approaches still rely predominantly on visual alignment, static geometry checks, or ungrounded self-assessments~\cite{zook2025grs,chen2026agentic}. Even when execution is used, a binary success or failure signal cannot isolate whether an error stems from the modeled world, the executed policy, or both. Effective refinement therefore requires structured, execution-grounded feedback that answers three complementary questions~\cite{xu2025formalizing}, namely (1) \textit{whether the reconstructed world matches visual observations}, (2) \textit{whether it supports physically feasible interactions}, and (3) \textit{whether the target task can be completed while satisfying functional and safety requirements}.

To this end, we propose \texttt{ExecWorld}, an agentic framework that transforms embodied manipulation videos into simulation-ready worlds comprising 3D scene assets, robot configurations, manipulation tasks, and policies. Unlike modular asset-retrieval pipelines or methods limited to local alignment and static checks, \texttt{ExecWorld} systematically validates world-modeling assumptions via an iterative execute-feedback-refine cycle powered by \texttt{ExecWorld-harness}. Specifically, \texttt{ExecWorld} initializes a hierarchical world representation from the input video, modeling each object as a 3D asset with mesh geometry and physical properties, and incorporates robot configurations alongside both the demonstrated task and supplementary probing tasks designed to test physical and interactive asset properties.

In each iteration, policy rollouts produce trajectories capturing robot motion, object interaction, and task outcomes, from which \texttt{ExecWorld-harness} extracts structured, quantified feedback across visual consistency, physical validity, and task constraints. Visual feedback verifies geometric, appearance, and pose alignment against video observations. Physical feedback evaluates kinematic and dynamic feasibility for both assets and the robot. Task constraints inspect task-critical parameters against functional and safety requirements, exposing assumptions that appear visually or physically plausible yet violate task semantics. By grounding revisions in explicit multi-level measurements rather than binary outcomes or subjective critiques, \texttt{ExecWorld} pinpoints failure sources and progressively refines both the world and its policies into a simulation-ready environment.

We evaluate \texttt{ExecWorld} on Video2World~\cite{tang2026video2world}, a benchmark for agentic video-to-simulation world modeling across diverse scenes and task families from robot and human demonstrations. Results show that \texttt{ExecWorld} substantially outperforms existing agentic baselines, producing physically valid and functionally reliable simulation environments.

Our main contributions are summarized below.
\begin{itemize}
    \item We present \texttt{ExecWorld}, an agentic framework that synthesizes simulation-ready worlds comprising 3D scene assets, robot configurations, manipulation tasks, and policies from embodied videos via an iterative execute-feedback-refine loop.
    \item We design a structured and quantified execution-feedback mechanism that grounds iterative world refinement by the agent in measurable evidence across visual consistency, physical validity, and task constraints.
    \item Experiments on Video2World~\cite{tang2026video2world} demonstrate that \texttt{ExecWorld} outperforms recent agentic baselines, achieving a clear margin on complex manipulation tasks.
\end{itemize}

%% file: sec/2_rel_works.tex
\section{Related Works}

\noindent\textbf{Real-to-Sim World Modeling.}
Real-to-Sim methods reconstruct interactive worlds from real-world observations. Early work focused on reconstructing object and scene geometry to reduce the manual effort of building editable simulation environments~\cite{dai2024acdc,qin2026lucida,han2026re3sim}. While geometry establishes the shapes and spatial arrangement of assets~\cite{wang2026arthoi}, physical interaction additionally requires specifying how they move and respond to contact. Related methods therefore model articulation and physical properties~\cite{le2025articulate,cao2026physx,zhou2026articraft,yang2025physworld}. Physics-based optimization and simulation feedback further improve dynamic behavior and physical validity~\cite{chen2026agentic,he2026neoworld,li2025dso,zhang2024physdreamer,jiang2025phystwin}.
These capabilities enable demonstration reproduction, policy improvement, policy evaluation, and task-data generation through simulated manipulation~\cite{torne2024reconciling,ranawaka2026simfoundry,li2024evaluating,ha2023scaling,3692070.3694197,ye2025video2policy,wang2024gensim,robocasa2024,yang2024holodeck,pfaff2026scenesmith,xia2026sage}. GRS~\cite{zook2025grs} jointly generates simulations and tests for specified tasks, routing test results and runtime errors to simulation or test revision. Real2Gym~\cite{ren2026real2gym} combines event-level visual and contact checks with physical execution to validate reconstructed interactions and acquire reusable manipulation skills. In comparison, \texttt{ExecWorld} grounds joint world and policy refinement in quantitative execution feedback when reconstructing worlds from complex, in-the-wild manipulation videos. By linking visual, physical, and task-level measurements and constraint violations to relevant assets and execution steps, it provides explicit evidence to guide revision decisions.

\noindent\textbf{MLLM Agents for Embodied Tasks}.
As language-model agents extend from digital tool use~\cite{codeact,yang2024swe,wang2025openhands,jimenez2024swebench,yang2025swebench,xie2024osworld} to physical interaction, executable programs serve as the intermediate connecting task-level reasoning with perception, spatial reasoning, and robot control~\cite{liang2023code,huang2023voxposer,yang2024thinking}. Building on interactive planning~\cite{huang2022inner}, multimodal embodied agents interleave program synthesis and execution, using visual observations and execution outcomes to inform subsequent action selection~\cite{fu2026cap,shi2025maestro}. Recent systems further analyze multimodal execution traces to localize failures and consolidate task experience into reusable skill knowledge~\cite{lu2026aspire}.

Related agentic workflows extend these capabilities to reconstruct runnable worlds~\cite{chen2026agentic,gao20263dcodebench}, and iteratively refine assets through physics-based validation~\cite{he2026neoworld}. These efforts extend to acquiring reusable manipulation skills from simulated interactions~\cite{ren2026real2gym}, co-evolving environment generation and policy training using failure diagnoses and learning progress~\cite{yu2026coda}, and benchmarking agents on the joint reconstruction of environments and executable robot behaviors from video~\cite{tang2026video2world}. \texttt{ExecWorld} treats world construction as a sequence of revisable decisions, where assumptions made from incomplete observations shape subsequent manipulation. The agent must then decide which earlier modeling or control choices to reconsider as their consequences emerge during execution.

\begin{figure*}
  \centering
  \includegraphics[width=0.99\linewidth]{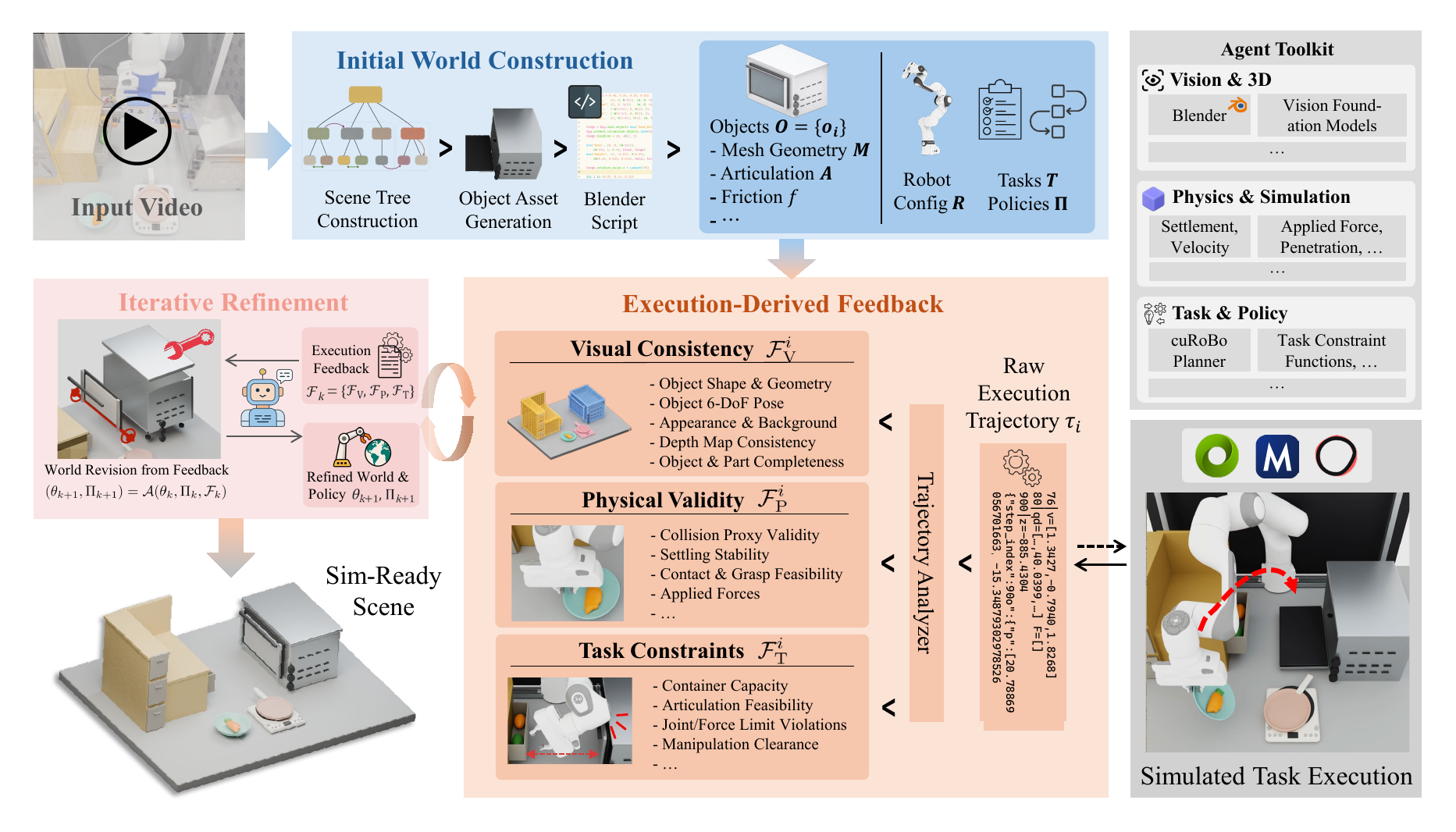}
  \vspace{-4mm}
  \caption{Overview of \texttt{ExecWorld}. Given an input video demonstrating embodied manipulation, \texttt{ExecWorld} first constructs an initial world draft comprising object assets with physical attributes, a robot configuration, manipulation tasks, and their corresponding policies. The world is then iteratively revised through an execution-refinement loop: at each iteration, the simulator executes the current policies in the current world, and the resulting raw simulation trajectories are analyzed to derive quantitative feedback on visual consistency, physical validity, and task constraints. This evidence guides targeted revisions to the scene assets, robot configuration, or policies.}
  \label{fig:main_pipeline}
  \vspace{-4mm}
\end{figure*}

%% file: sec/3_method.tex
\section{Method}
\label{sec_method}

\subsection{Problem Formulation \& Overview}

Given an input video $\mathcal{V}$, which may contain monocular or multi-view observations of either robotic or human manipulation, together with an optional task instruction $p_{\mathrm{input}}$, \texttt{ExecWorld} constructs a world $\theta = \left(S, R, T\right)$ in simulator $\mathcal{E}$, comprising a 3D scene $S$, a robot configuration $R$, and a set of manipulation tasks $T=\{t_i\}$. For each task $t_i$, the agent generates a corresponding executable policy $\pi_i$, forming a policy set $\Pi= \{ \pi_i \mid t_i\in T\}$.

As illustrated in Fig.~\ref{fig:main_pipeline}, \texttt{ExecWorld} first constructs an initial world draft $\theta_0$, comprising an initial scene $S_0$, robot configuration $R_0$ and a set of manipulation tasks $T_0$. From the input video, it also derives the corresponding initial manipulation policies $\Pi_0$ and expresses them as executable code. At each iteration $k$, the simulator executes $\Pi_k$ in the current world $\theta_k$, and \texttt{ExecWorld-harness} analyzes the resulting trajectories to produce structured feedback $\mathcal{F}_k$, comprising three levels of assessment: visual consistency $\mathcal{F}_\textrm{V}$, physical validity $\mathcal{F}_\textrm{P}$, and task constraints $\mathcal{F}_\textrm{T}$ (Sec.~\ref{sec: stage2}). The agent then interprets the feedback and updates the world through an iterative refinement process:

\begin{equation}
    (\theta_{k+1},\Pi_{k+1}) = \mathcal{A}(\theta_k,\Pi_k,\mathcal{F}_k),
\end{equation}

where $\mathcal{A}$ denotes the agent's feedback-guided revision process. This execution-feedback-refinement cycle continues across successive iterations, progressively improving the constructed world and its associated manipulation policies (Sec.~\ref{sec: stage3}).

\subsection{Initial World Construction}
\label{sec: stage1}

\noindent\textbf{Hierarchical Scene Analysis}.
Given a monocular or multi-view RGB video, the agent constructs a semantically attributed hierarchical scene tree $\mathcal{T}_S$ under the guidance of scene-analysis skills provided by the harness. Leaf nodes describe each individual object in the scene, while non-leaf nodes explicitly encode their spatial configurations and functional dependencies, capturing how objects are spatially organized and jointly involved in manipulation tasks. This relational structure supports subsequent asset construction and task planning, particularly by exposing object dependencies in complex sequential interactions. The agent further employs SAM2~\cite{ravi2025sam}-based segmentation and image-cropping tools to facilitate object identification and reduce omissions.

\noindent\textbf{Building Physically Attributed Assets}.
After constructing the scene hierarchy, the agent enumerates individual object nodes and instantiates them as standalone USD assets with corresponding mesh geometries and physical attributes. For objects with regular or structured geometries, including tools, containers, and other manufactured components, the agent employs Blender scripts to construct mesh geometries based on visual observations and semantic priors. For irregular objects, it can use either procedural Blender modeling or TRELLIS~\cite{xiang2025structured} to generate meshes. Following geometry generation, collision proxies are constructed using convex decomposition, while articulation structures, object poses, mass, inertia, friction, and other physical parameters are assigned by the agent based on its prior knowledge. Properties that remain underconstrained by visual observations are treated as modeling hypotheses $h_j$ to be subsequently examined through task execution. The harness maintains a list of textual descriptions of these hypotheses, which the agent can access and update throughout the refinement process.

To complement the MLLM agent's high-level reasoning with efficient, fine-grained numerical perception, the harness provides a visual perception toolkit through MCP interfaces, combining vision foundation models with vision utilities. SAM2~\cite{ravi2025sam}, Depth Anything 3~\cite{lin2025depth}, and WiLoR~\cite{potamias2025wilor} provide object masks, depth estimates, and frame-wise 3D hand poses, while the utilities support quantitative analysis. Together, these components provide explicit spatial measurements for precise 3D reasoning and asset construction.
For human demonstrations, WiLoR is used to estimate hand motion trajectories as a reference for relative motion of end effector and pose changes of dexterous hand.
Finally, the object assets and their grounded attributes are assembled into a unified USD scene and loaded into Isaac Sim~\cite{gao2026nvidia}.

After constructing the scene assets, the agent configures the target robot and formulates the manipulation task demonstrated in the input video.
The robot configuration $R$ comprises only the robot base pose and initial joint positions, including those of the end effector. The harness keeps the robot's intrinsic physical parameters, including drive gains, force and velocity limits, link masses, and friction coefficients, fixed at their predefined values and rejects any modifications to them.
It also prohibits the introduction of artificial joints that attach scene objects to the robot, ensuring that grasping relies on simulated physical contact.

Beyond the demonstrated task, the agent designs supplementary probing tasks based on the recorded modeling hypotheses $h_j$. These tasks examine visually underconstrained asset properties and interaction capabilities, such as articulation, collision geometry, and center of mass. They can target any scene object, including those not manipulated in the input demonstration.

For each task $t_i$, the agent generates an executable evaluation function that queries simulation trajectories $\tau_{i}$ and returns a predefined task-progress state value. Manipulation policies $\pi_i$ are represented as executable code~\cite{liang2023code}. The agent specifies key end-effector waypoints and generates corresponding robot motion sequences using cuRobo-based inverse kinematics and collision-aware motion planning~\cite{sundaralingam2023curobo}. The harness maintains a separate, editable set of executable policies for the supplementary tasks.

\begin{figure*}
  \centering
  \includegraphics[width=0.99\linewidth]{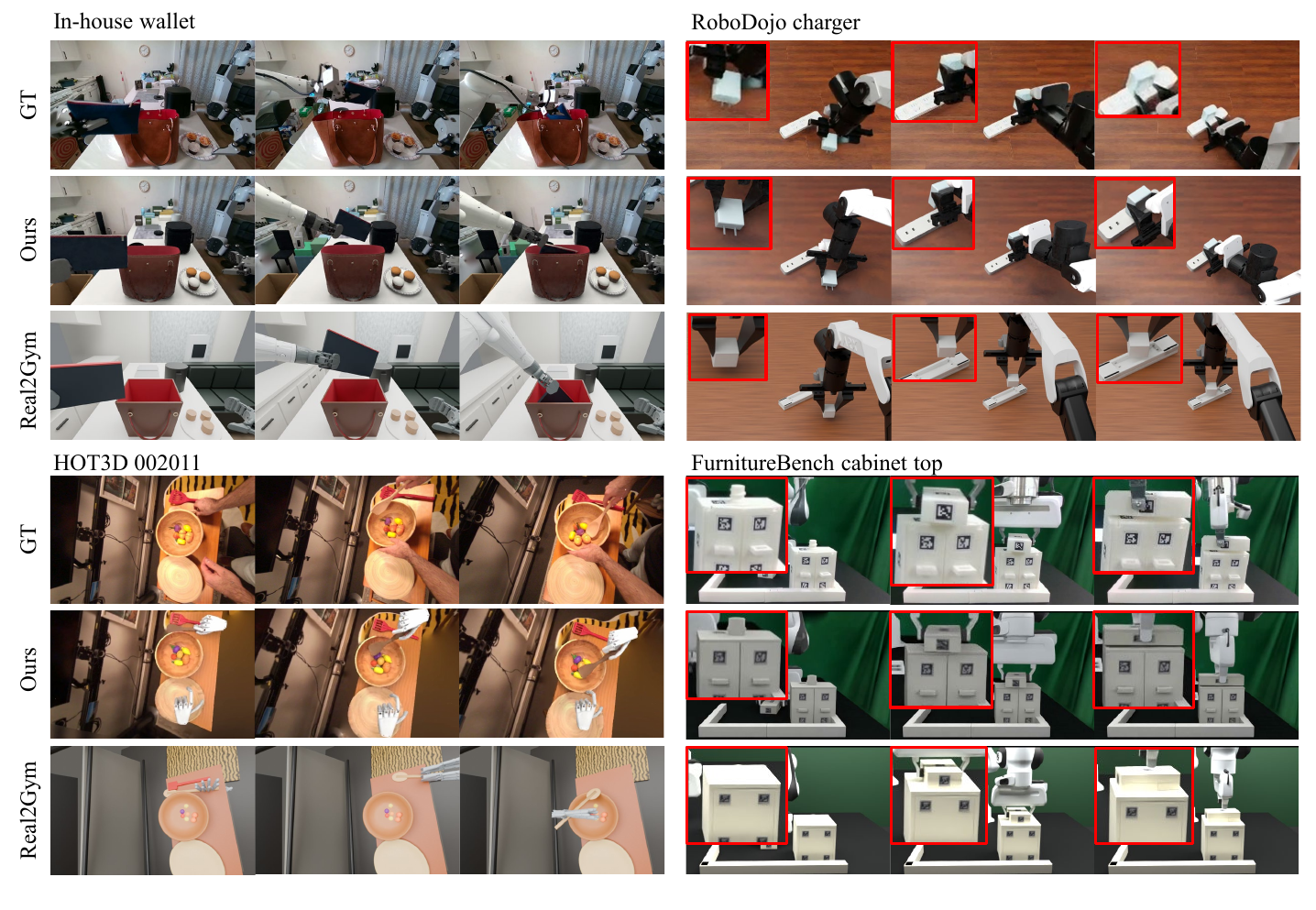}
  \vspace{-6mm}
  \caption{Qualitative comparison of real-to-sim task executions between \texttt{ExecWorld} and Real2Gym~\cite{ren2026real2gym} on V2W-\textit{Hard}.}
  \vspace{-4mm}
  \label{fig:qualitative_main}
\end{figure*}

\subsection{Execution-Derived Feedback}
\label{sec: stage2}

Given a manipulation task $t_i$ and its corresponding policy $\pi_i$, the simulator executes the policy in the current world $\theta$, producing an execution trajectory $\tau_i$. Each trajectory records the physical states of the simulated environment over time, including object poses, joint positions and velocities, contact forces, collisions, and penetrations, together with other available simulation states and execution signals.

Based on $\tau_i$, the \texttt{ExecWorld-harness} derives structured feedback $\mathcal{F}_i$ at three complementary levels:

\begin{equation}
\mathcal{F}_i =
\left\{
\mathcal{F}_{\mathrm{V}}^i,
\mathcal{F}_{\mathrm{P}}^i,
\mathcal{F}_{\mathrm{T}}^i
\right\},
\end{equation}
which assess visual consistency, physical validity, and task constraints, respectively. These feedback levels evaluate the constructed world progressively from static observational alignment to physical feasibility and more complicated task-specific constraints. The harness derives feedback from supplementary probing tasks in the same way as it does for the demonstrated task, providing additional evidence for the agent to reassess and update its modeling hypotheses.

See the supplementary material for visual and physical checks (Table~A), examples of task constraints (Table~B), and notation (Table~C).

\noindent\textbf{Visual Consistency}. Global visual differences in raw simulator renderings lack explicit correspondence to instance-specific revision targets. To address this, the harness leverages the visual toolkit and hierarchical scene tree to derive instance-level feedback. For each instance, it compares the rendered and observed masks $m_i^{\mathcal{E}}$ and $m_i^o$ using mask IoU, bounding-box IoU, area ratio, centroid distance, and boundary F1. The harness can also compute the median depth offset $\Delta d_i$ over the overlapping masks after scale alignment. In world space, we track changes in each object's 6-DoF pose during execution and use surface Chamfer distance to evaluate geometric accuracy. To assess appearance, the agent inspects rendered RGB frames alongside the corresponding input frames. These instance- and attribute-specific measurements provide localized, actionable guidance for revising object geometry, spatial configurations, and appearance.

\noindent\textbf{Physical Validity}. To reproduce the successful manipulation shown in the input video, the constructed world \(\theta\) must admit stable resting states \(s_0\) and \(s_T\) and a physically feasible, safe policy \(\pi_i\) for task completion. We first check collision-proxy consistency with visual meshes. To assess static stability, we measure object displacements, residual speeds, and joint tracking errors after an initial settling period. We also check whether the objects come to rest at the end of execution. These checks primarily target invalid asset representations, spatial configurations, and initial conditions.

We then evaluate dynamic feasibility by executing robot manipulation tasks involving the target objects. At each sampled timestep $t$, the harness records joint-limit violations $j_t^{\text{limit}}(a)$, joint velocities $v_t^a$, and tracking errors $e_t^{track}(a)$, where $a$ indexes the joint. These measurements and constraint violations guide the refinement of visually underconstrained properties. Using this evidence, the agent assesses whether the robot trajectory and modeled object properties, including dimensions, mass, friction, and collision proxies, support the required manipulation tasks.

For task-level safety assessment, the harness also records the net contact force $f_t^a$ on each monitored robot body $a$ throughout execution, along with contact impulses $I_t^a$ and penetration measurements $u_t^a$.

\noindent\textbf{Task Constraints}.
We evaluate the initial modeling hypotheses $h_j$ along two complementary dimensions: \emph{execution safety} and \emph{functional feasibility}. Execution safety assesses whether the recorded physical measurements satisfy task-specific safety bounds throughout execution. When these measurements indicate a risk of robot damage, the agent examines whether the violation stems from incorrect modeling hypotheses $h_j$, such as assumptions about occluded geometry, or from errors in the manipulation policy $\pi_i$. Functional feasibility assesses whether the modeled asset geometry and properties support the required task outcome. Even when execution is physically safe, a socket may be too shallow for full insertion, or a bowl may lack sufficient internal capacity to hold all the fruit required by the task, rendering the task infeasible in the reconstructed world.

To evaluate these hypotheses, the agent implements multiple evaluation functions using task-feedback tools. The function queries raw observations at specified timesteps of $\tau_i$ and returns measurements $r_j=g_j(\tau_i)$. Each functional condition $(g_j,\mathcal{B}_j)$ pairs a measurement function with its admissible values for success, yielding the task-completion indicator
\begin{equation}
    \hat{y}=\prod_{j=1}^{J}\mathds{1}[r_j\in\mathcal{B}_j].
\end{equation}
During refinement, the agent considers a rollout successful only when $\hat{y}=1$ and the associated physical constraints are satisfied:
\begin{equation}
    \prod_{k\in K_T}\mathds{1}[v_k\le b_k]=1,
\end{equation}
where $v_k$ and $b_k$ denote corresponding execution-derived physical measurements and safety bounds.

The measured task values and individual constraint violations identify which functional and physical requirements remain unmet, rather than reporting binary success alone. Together with instance-level visual measurements and physical execution signals, they guide the agent in reassessing the initial modeling hypotheses $h_j$ and determining whether to revise asset properties, spatial configurations, manipulation policies, or a combination thereof.

\subsection{Feedback Driven Refinement}
\label{sec: stage3}

At iteration $k$, the agent uses $\mathcal{F}_k$ to reassess the current world $\theta_k$ and policies $\Pi_k$. It links instance-level visual discrepancies, physical constraint violations, and unmet task conditions to the relevant modeling hypotheses $h_j$ and policy decisions. This joint assessment guides the selection of revision targets, including asset properties, spatial configurations, robot configurations, and manipulation policies. The agent summarizes the supporting evidence and proposed revisions, updates the world and policies, and records the revised hypotheses.
Each committed world revision is frozen as a new version and re-rendered from all input viewpoints. The harness then reassesses visual consistency against the input observations and reports feedback again, especially mean $IoU$ and depth changes over foreground objects. The agent uses this feedback to identify and correct or revert task-driven revisions that compromise visual consistency.
The updated policies are then executed in the revised world to test whether the identified discrepancies and constraint violations are resolved, yielding feedback $\mathcal{F}_{k+1}$ for the next iteration.

\input{tables/main_v2w50}
\input{tables/main_v2w18eh}

%% file: tables/main_v2w50.tex
\begin{table*}[t]
\centering
\caption{\textbf{Overall performance on Video2World~\cite{tang2026video2world}}. V2W-HAR is a manually refined reference constructed using privileged information and is excluded from ranking.  Metrics are averaged across task families.
}
\vspace{-2mm}
\label{tab:mainv2w50}
\small
\setlength{\tabcolsep}{4pt}
\resizebox{\ifdim\width>\textwidth\textwidth\else\width\fi}{!}{%
\begin{tabular}{ll*{10}{c}}
\toprule
 & & V2WScore & Build & \multicolumn{2}{c}{Functionality} & \multicolumn{3}{c}{Geometry} & \multicolumn{3}{c}{Dynamics} \\
\cmidrule(lr){3-3} \cmidrule(lr){4-4} \cmidrule(lr){5-6} \cmidrule(lr){7-9} \cmidrule(lr){10-12}
 & & Score & Rate & Success & Progress & Scene CD & Shape CD & Size err. & T-APE & R-APE & T-RPE \\
Method & Backbone & (0--100)\,$\uparrow$ & (\%)\,$\uparrow$ & (\%)\,$\uparrow$ & (0--1)\,$\uparrow$ & (cm)\,$\downarrow$ & (cm)\,$\downarrow$ & (cm)\,$\downarrow$ & (cm)\,$\downarrow$ & (deg)\,$\downarrow$ & (cm)\,$\downarrow$ \\
\midrule
\textcolor{gray}{V2W-HAR}~\cite{tang2026video2world} & \textcolor{gray}{---} & \textcolor{gray}{74.24} & \textcolor{gray}{100.0} & \textcolor{gray}{58.8} & \textcolor{gray}{0.70} & \textcolor{gray}{2.19} & \textcolor{gray}{0.15} & \textcolor{gray}{0.43} & \textcolor{gray}{9.40} & \textcolor{gray}{41.09} & \textcolor{gray}{2.42} \\
\midrule
V2WAgent~\cite{tang2026video2world} & Claude Fable 5.1 & 48.52 & 93.1 & 25.5 & 0.53 & 5.35 & 1.00 & 2.78 & 18.71 & 104.61 & 8.25 \\
V2WAgent~\cite{tang2026video2world} & GPT-6 Astra & 43.55 & 93.1 & 10.7 & 0.33 & 6.23 & \textbf{0.69} & \textbf{1.62} & 20.78 & 95.08 & 6.19 \\
\texttt{ExecWorld} & GPT-6 Astra & \textbf{68.14} & \textbf{100.0} & \textbf{58.8} & \textbf{0.74} & \textbf{3.44} & 0.99 & 2.55 & \textbf{6.97} & \textbf{71.04} & \textbf{1.64} \\
\bottomrule
\end{tabular}%
}
\end{table*}

%% file: tables/main_v2w18eh.tex
\begin{table*}[t]
\centering
\caption{\textbf{Comparison with Real2Gym~\cite{ren2026real2gym} on the 18-instance subset} (V2W-Easy: 6, V2W-Hard: 12). Real2Gym and \texttt{ExecWorld} run under the same time and model token budget limitation. Values are means over instances. V2W-HAR is shown for reference only.}
\vspace{-2mm}
\label{tab:mainv2w18eh}
\small
\setlength{\tabcolsep}{4pt}
\resizebox{\ifdim\width>\textwidth\textwidth\else\width\fi}{!}{%
\begin{tabular}{lll*{12}{c}}
\toprule
 & & & V2WScore & Build & \multicolumn{2}{c}{Functionality} & \multicolumn{3}{c}{Geometry} & \multicolumn{3}{c}{Dynamics} & \multicolumn{2}{c}{Visual fidelity} \\
\cmidrule(lr){4-4} \cmidrule(lr){5-5} \cmidrule(lr){6-7} \cmidrule(lr){8-10} \cmidrule(lr){11-13} \cmidrule(lr){14-15}
 & & & Score & Rate & Success & Progress & Scene CD & Shape CD & Size err. & T-APE & R-APE & T-RPE & PSNR & SSIM \\
Split & Method & Backbone & (0--100)\,$\uparrow$ & (\%)\,$\uparrow$ & (\%)\,$\uparrow$ & (0--1)\,$\uparrow$ & (cm)\,$\downarrow$ & (cm)\,$\downarrow$ & (cm)\,$\downarrow$ & (cm)\,$\downarrow$ & (deg)\,$\downarrow$ & (cm)\,$\downarrow$ & (dB)\,$\uparrow$ & $\uparrow$ \\
\midrule
\multirow{5}{*}{Easy} & \textcolor{gray}{V2W-HAR}~\cite{tang2026video2world} & \textcolor{gray}{---} & \textcolor{gray}{91.09} & \textcolor{gray}{100.0} & \textcolor{gray}{83.3} & \textcolor{gray}{0.88} & \textcolor{gray}{0.90} & \textcolor{gray}{0.00} & \textcolor{gray}{0.00} & \textcolor{gray}{1.91} & \textcolor{gray}{14.75} & \textcolor{gray}{0.50} & \textcolor{gray}{N/A} & \textcolor{gray}{N/A} \\
 & Real2Gym~\cite{ren2026real2gym} & GPT-6 Astra & 80.98 & \textbf{100.0} & \underline{66.7} & 0.81 & 1.30 & 0.66 & 1.62 & 2.86 & 39.42 & 0.57 & 13.87 & 0.569 \\
 & \texttt{ExecWorld} & GPT-6 Astra & 89.03 & \textbf{100.0} & \textbf{83.3} & \textbf{0.94} & \textbf{0.93} & 0.79 & 1.73 & 2.54 & 10.28 & 0.51 & \underline{15.92} & \underline{0.655} \\
 & Codex & GPT-6.3 Astra & \underline{90.21} & \textbf{100.0} & \textbf{83.3} & 0.92 & 1.50 & \textbf{0.49} & \textbf{0.84} & \underline{1.72} & \underline{7.72} & \underline{0.36} & 12.05 & 0.457 \\
 & \texttt{ExecWorld} & GPT-6.3 Astra & \textbf{91.34} & \textbf{100.0} & \textbf{83.3} & \underline{0.92} & \underline{1.05} & \underline{0.63} & \underline{0.87} & \textbf{1.28} & \textbf{5.58} & \textbf{0.29} & \textbf{18.18} & \textbf{0.726} \\
\midrule
\multirow{5}{*}{Hard} & \textcolor{gray}{V2W-HAR}~\cite{tang2026video2world} & \textcolor{gray}{---} & \textcolor{gray}{61.46} & \textcolor{gray}{100.0} & \textcolor{gray}{33.3} & \textcolor{gray}{0.46} & \textcolor{gray}{1.75} & \textcolor{gray}{0.25} & \textcolor{gray}{0.74} & \textcolor{gray}{10.79} & \textcolor{gray}{61.77} & \textcolor{gray}{1.34} & \textcolor{gray}{N/A} & \textcolor{gray}{N/A} \\
 & Real2Gym~\cite{ren2026real2gym} & GPT-6 Astra & 42.92 & \underline{83.3} & 25.0 & 0.33 & 7.84 & 1.04 & 3.63 & 11.09 & 68.82 & 1.95 & 11.88 & 0.506 \\
 & \texttt{ExecWorld} & GPT-6 Astra & \underline{70.49} & \textbf{100.0} & \underline{66.7} & \underline{0.77} & \textbf{2.71} & 1.06 & 3.30 & 6.89 & \textbf{34.36} & 1.59 & \underline{17.15} & \underline{0.736} \\
 & Codex & GPT-6.3 Astra & 70.38 & \textbf{100.0} & 66.7 & 0.77 & 5.96 & \textbf{0.73} & \textbf{1.57} & \underline{4.95} & 71.22 & \textbf{0.88} & 13.97 & 0.494 \\
 & \texttt{ExecWorld} & GPT-6.3 Astra & \textbf{80.39} & \textbf{100.0} & \textbf{83.3} & \textbf{0.88} & \underline{3.03} & \underline{0.74} & \underline{1.91} & \textbf{4.66} & \underline{35.74} & \underline{1.04} & \textbf{18.31} & \textbf{0.764} \\
\midrule
\multirow{5}{*}{All} & \textcolor{gray}{V2W-HAR}~\cite{tang2026video2world} & \textcolor{gray}{---} & \textcolor{gray}{71.34} & \textcolor{gray}{100.0} & \textcolor{gray}{50.0} & \textcolor{gray}{0.60} & \textcolor{gray}{1.47} & \textcolor{gray}{0.16} & \textcolor{gray}{0.48} & \textcolor{gray}{7.66} & \textcolor{gray}{48.33} & \textcolor{gray}{1.04} & \textcolor{gray}{N/A} & \textcolor{gray}{N/A} \\
 & Real2Gym~\cite{ren2026real2gym} & GPT-6 Astra & 55.61 & \underline{88.9} & 38.9 & 0.49 & 5.53 & 0.91 & 2.92 & 8.00 & 60.42 & 1.49 & 12.54 & 0.527 \\
 & \texttt{ExecWorld} & GPT-6 Astra & 76.67 & \textbf{100.0} & \underline{72.2} & \underline{0.83} & \textbf{2.12} & 0.96 & 2.74 & 5.36 & \underline{27.48} & 1.23 & \underline{16.74} & \underline{0.709} \\
 & Codex & GPT-6.3 Astra & \underline{76.99} & \textbf{100.0} & 72.2 & 0.82 & 4.47 & \textbf{0.64} & \textbf{1.31} & \underline{3.81} & 53.08 & \textbf{0.71} & 13.33 & 0.482 \\
 & \texttt{ExecWorld} & GPT-6.3 Astra & \textbf{84.04} & \textbf{100.0} & \textbf{83.3} & \textbf{0.89} & \underline{2.37} & \underline{0.70} & \underline{1.54} & \textbf{3.47} & \textbf{27.13} & \underline{0.79} & \textbf{18.26} & \textbf{0.751} \\
\bottomrule
\end{tabular}%
}
\vspace{-4mm}
\end{table*}

%% file: sec/4_experiment_n.tex
\begin{figure*}
  \centering
  \includegraphics[width=0.99\linewidth]{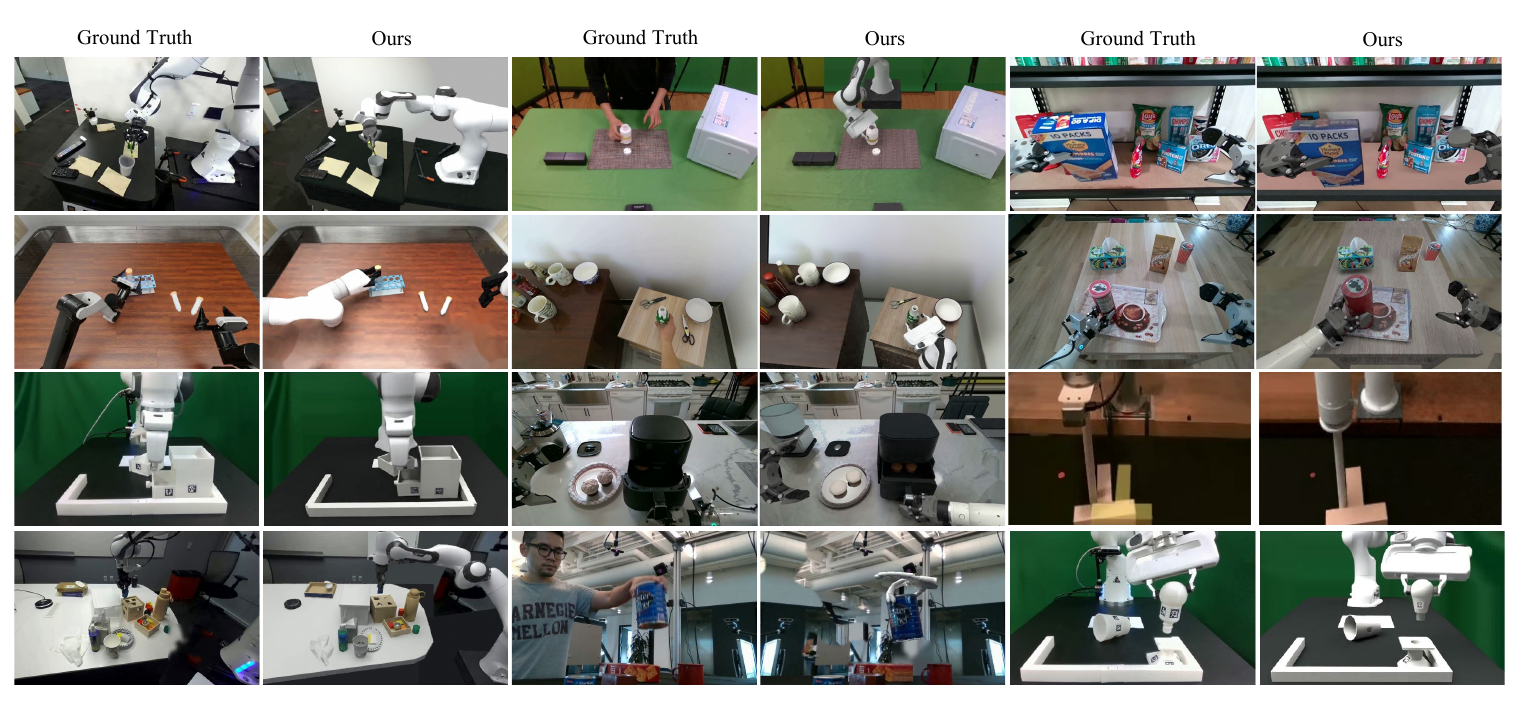}
  \vspace{-2mm}
  \caption{Qualitative results of \texttt{ExecWorld} on FurnitureBench~\cite{heo2025furniturebench}, Push-T, RoboDojo~\cite{chen2026robodojo}, In-house, HOI4D~\cite{liu2022hoi4d}, DROID~\cite{khazatsky2024droid}, DexYCB~\cite{chao2021dexycb} and OakInk~\cite{yang2022oakink} videos.}
  \label{fig:qualitative_supp}
\end{figure*}

\section{Experiments}

\subsection{Experimental Setup}

\noindent\textbf{Implementation Details}.
\texttt{ExecWorld-harness} is built on Smolagents~\cite{roucher2025smolagents}, an open-source agentic framework, and extends it with our agent loop, simulation execution interface, feedback toolkit, and MCP integrations. GPT-6 Astra serves as the backbone model. For physical simulation, we use Isaac Sim 5.1~\cite{gao2026nvidia} with PhysX and a default physics timestep of 4 ms, employing path tracing at 4 samples per pixel for scene inspection and ray-traced rendering during policy execution.

The harness uses a sandbox with controlled access to prevent both our agent and the baseline agent from accessing ground-truth annotations and private evaluation criteria during world construction and policy refinement. It also maintains comprehensive logs of agent interactions, including model requests and responses, executed code, tool calls with their arguments and outputs, rendered observations, policy rollouts, and per-request costs. These records support policy replay and post-hoc analysis, including inspection of potentially unauthorized access attempts.

\noindent\textbf{Evaluation Protocol}.
We evaluate \texttt{ExecWorld} on Video2World~\cite{tang2026video2world}, which curates real-world videos of robot manipulation and human hand-object interaction from public datasets such as DROID~\cite{khazatsky2024droid}, FurnitureBench~\cite{heo2025furniturebench}, RoboDojo~\cite{chen2026robodojo}, HOI4D~\cite{liu2022hoi4d}, HOT3D~\cite{banerjee2025hot3d}, and an in-house household dataset. The resulting collection spans diverse embodiments, scene configurations, and manipulation tasks.
To further examine performance across difficulty levels, we additionally select 18 instances from this evaluation subset to form V2W-18, comprising 6 \textit{Easy} and 12 \textit{Hard} instances, categorized by scene and manipulation complexity. The \textit{Easy} set contains simple scenes with few assets and gripper-based pick-and-place tasks, while the \textit{Hard} set involves more complex scenes and object assets, and covers long-horizon manipulation tasks and challenging manipulation poses.

Following Video2World's official metric definitions and reporting protocol, we report \textit{geometry} metrics (scene/object Chamfer distances and absolute size error), \textit{functionality} metrics (Task Success and Task Progress), and \textit{dynamics} metrics (translation/rotation APE and translation RPE), alongside Build Rate and the overall V2WScore, which aggregates these three groups of metrics into a single measure of reconstruction quality. We additionally report PSNR and SSIM as supplementary metrics of visual fidelity, without incorporating them into V2WScore.

\noindent\textbf{Baselines}.
We compare \texttt{ExecWorld} with Real2Gym~\cite{ren2026real2gym}, an agentic framework that reconstructs simulation environments and reproduces demonstrated interactions from video. Its refinement process relies on agent-directed verification without systematic quantitative feedback. Both methods are evaluated on V2W-18 using the same GPT-6 Astra backbone and evaluation pipeline.

We additionally report Video2World's human-assisted reference (V2W-HAR), constructed using privileged source annotations and assets with iterative manual refinement. It serves as a non-automated reference on the corresponding subsets. For broader context, we also include the results reported by Video2World for its coding-agent baselines using GPT-6 Astra and Claude Fable 5.1 on the full benchmark.

\input{tables/ablation_v2w18eh_full}

\begin{figure*}
  \centering
  \includegraphics[width=0.99\linewidth]{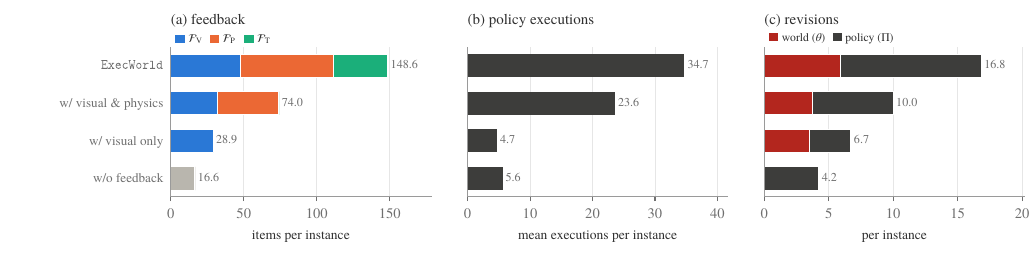}
  \vspace{-3mm}
  \caption{\textbf{Agent behavior under feedback ablations on V2W-18.} Panels show mean per-instance counts of \textbf{(a)} recorded feedback items, \textbf{(b)} policy executions, and \textbf{(c)} world and policy revisions. In (a), the gray bar represents items recorded through self-initiated inspections in the variant without harness-derived feedback. All variants retain access to raw simulation records.}
  \vspace{-2mm}
  \label{fig:ablation_feedback_stats}
\end{figure*}

\subsection{Main Results}

\noindent\textbf{Quantitative Results}.
As shown in Table~\ref{tab:mainv2w50}, \texttt{ExecWorld} achieves an overall V2WScore of 68.14 with a 100\% world build success rate on Video2World~\cite{tang2026video2world}. Our main gains come from the Functionality dimension, with a manipulation success rate of 58.8\%, substantially exceeding the reported coding-agent results. The constructed worlds also support high-quality reproduction of the demonstrated manipulation through physical execution, achieving 6.97 T-APE and 71.04 R-APE in the task dynamics evaluation. On geometry metrics, our method achieves quality comparable to that of the baselines. These results support reliable, task-grounded real-to-sim world modelling, in which task-execution-based feedback guides the joint refinement of asset properties and manipulation policies toward functional feasibility.

Table~\ref{tab:mainv2w18eh} presents the results on the V2W-18 dataset. \texttt{ExecWorld} outperforms Real2Gym in V2WScore (76.67 vs.\ 55.61) and task success (72.2\% vs.\ 38.9\%). Gains are more pronounced on \textit{Hard}, with a 27.57-point V2WScore improvement and task success increasing from 25.0\% to 66.7\%, alongside improvements in scene CD and manipulation dynamics. This pattern is consistent with the importance of reassessing visually underconstrained modeling hypotheses when constructing worlds for complex manipulation. These gains are accompanied by higher visual fidelity, with PSNR increasing from 12.54 to 16.74 dB. Despite the higher geometric fidelity of V2W-HAR, \texttt{ExecWorld} successfully completes twice as many tasks on V2W-\textit{Hard} (8 vs. 4 out of 12), suggesting that jointly refining collision proxies and manipulation policies through execution feedback can improve functional feasibility.

\noindent\textbf{Qualitative Results}.
Figure~\ref{fig:qualitative_main} shows 4 instances from V2W-\textit{Hard}, illustrating consistent improvements in visual, geometric, and physical fidelity, as well as task constraint satisfaction. In the RoboDojo-charger scene, \texttt{ExecWorld} recovers the geometric features required for plug insertion, including the plug pins and socket openings absent from the Real2Gym reconstruction. In the in-house wallet and FurnitureBench instances, \texttt{ExecWorld} preserves the geometric and functional properties required for the demonstrated tasks, whereas inaccuracies in Real2Gym's object assets limit task-execution fidelity. This advantage extends to scenes involving dexterous hand and challenging grasp poses, where \texttt{ExecWorld} consistently reproduces the demonstrated interactions. Figure~\ref{fig:qualitative_supp} demonstrates our real-to-sim performance across diverse scenarios.

\subsection{Analysis}

\paragraph{Ablation of Feedback Dimensions}.

To ablate grounded and hierarchical feedback for world refinement, we progressively disable task constraints, physical validity, and visual consistency feedback, keeping the backbone model fixed. Across all variants, the agent retains full access to the raw numerical records underlying all three feedback dimensions throughout refinement. We ablate only the corresponding evidence compiler and toolkit from harness components, which interpret the raw trajectories to evidence on specific instances, attributes, and execution timesteps. The agent remains free to inspect the raw records and derive the omitted assessments itself. This evaluates the added value of grounded, traceable feedback for world refinement beyond raw execution.

As shown in Table~\ref{tab:ablv2w18eh_full}, performance on V2W-\textit{Easy}, which contains simple scenes and manipulation tasks, is less sensitive to feedback removal. In contrast, V2W-\textit{Hard} exhibits a progressive decline in V2WScore, highlighting the increasing value of feedback as scene and manipulation become more physically demanding.
We also observe that, relative to the variant without harness-derived feedback, visual-only feedback improves geometry, but reduces task success and progress. This suggests that the agent may overlook physical constraints and task-execution checks, especially when given guidance disproportionately emphasizes visual consistency. Conversely, geometric adjustments guided by feedback on task constraints may slightly compromise geometric accuracy. Adding physical validity feedback raises task success and progress to 41.7\% and 0.51 while maintaining geometric fidelity. Task-constraint feedback further improves task performance, with less than $1 \, \mathrm{cm}$ of additional error in the reported geometric metrics.
When depth is estimated from monocular RGB video, limited image resolution and occlusion can obscure small geometric discrepancies. As a result, parts that appear well aligned in the image may still jam during manipulation. Given the same monocular RGB input, the agent uses task-constraint feedback to refine dimensions that are difficult to infer from visual observations alone, such as opening clearances and wall thicknesses in partially occluded regions. These adjustments introduce size deviations of approximately \mbox{0.2--1.0\,cm}. \mbox{On V2W-\textit{Hard}}, task success increases from 8.3\% with visual feedback alone to 66.7\% with full feedback.

\paragraph{Agent Behavior under Feedback Ablations.}
Without harness-derived feedback, the agent still inspects raw simulation records (Fig.~\ref{fig:ablation_feedback_stats}). In the first refinement cycle, it averages 5.6 policy executions and 4.2 policy revisions per instance, with no recorded world revisions. The full harness also supports unrendered policy trials and scene revisions during execution. Across complete trajectories, \texttt{ExecWorld} averages 34.7 policy executions, 10.9 policy revisions, and 5.9 world revisions per instance.

One such revision followed a failed insertion in the RoboDojo charger task. The charger stopped 11\,mm above its seated position and toppled when the gripper released it. By comparing the rollout with the input video, the agent identified a misalignment between the charger pins and the openings in the socket's collision proxy. It rotated the pair of openings by $90^\circ$ and retried the insertion. Both pins entered the socket, and the charger remained upright after release.

%% file: tables/ablation_v2w18eh_full.tex
\begin{table*}[t]
\centering
\caption{\textbf{Ablation of execution feedback} on the 18-instance subset (Easy: 6, Hard: 12). \emph{w/o feedback} removes all execution feedback, while other variations gradually incorporate visual, physics, and task feedback. Values are means over instances.}
\label{tab:ablv2w18eh_full}
\small
\setlength{\tabcolsep}{4pt}
\resizebox{\ifdim\width>\textwidth\textwidth\else\width\fi}{!}{%
\begin{tabular}{ll*{12}{c}}
\toprule
 &  & V2WScore & Build & \multicolumn{2}{c}{Functionality} & \multicolumn{3}{c}{Geometry} & \multicolumn{3}{c}{Dynamics} & \multicolumn{2}{c}{Visual fidelity} \\
\cmidrule(lr){3-3} \cmidrule(lr){4-4} \cmidrule(lr){5-6} \cmidrule(lr){7-9} \cmidrule(lr){10-12} \cmidrule(lr){13-14}
 & & Score & Rate & Success & Progress & Scene CD & Shape CD & Size err. & T-APE & R-APE & T-RPE & PSNR & SSIM \\
Split & Method  & (0--100)\,$\uparrow$ & (\%)\,$\uparrow$ & (\%)\,$\uparrow$ & (0--1)\,$\uparrow$ & (cm)\,$\downarrow$ & (cm)\,$\downarrow$ & (cm)\,$\downarrow$ & (cm)\,$\downarrow$ & (deg)\,$\downarrow$ & (cm)\,$\downarrow$ & (dB)\,$\uparrow$ & $\uparrow$ \\
\midrule
\multirow{4}{*}{Easy} & w/o feedback  & 80.88 & \textbf{100.0} & 66.7 & 0.71 & 1.38 & 0.66 & 1.26 & 3.79 & 14.88 & 0.58 & 10.88 & 0.430 \\
 & w/ visual only  & 83.90 & \textbf{100.0} & 66.7 & 0.86 & \textbf{0.86} & \textbf{0.44} & \textbf{0.86} & 4.58 & 17.66 & 0.63 & 16.46 & 0.645 \\
 & w/ visual \& physics  & 79.73 & \textbf{100.0} & 50.0 & 0.78 & 1.18 & 0.69 & 1.14 & 4.34 & \textbf{9.78} & 0.70 & \textbf{17.26} & \textbf{0.698} \\
 & w/ visual \& physics  \& task  & \textbf{89.03} & \textbf{100.0} & \textbf{83.3} & \textbf{0.94} & 0.93 & 0.79 & 1.73 & \textbf{2.54} & 10.28 & \textbf{0.51} & 15.92 & 0.655 \\
\midrule
\multirow{4}{*}{Hard} & w/o feedback  & 45.34 & 91.7 & 27.3 & 0.36 & 8.70 & 1.35 & 4.85 & 11.02 & 71.75 & 1.59 & 14.30 & 0.512 \\
 & w/ visual only  & 46.10 & \textbf{100.0} & 8.3 & 0.20 & 2.18 & \textbf{0.85} & \textbf{2.27} & 12.71 & 60.48 & 1.93 & 15.59 & 0.707 \\
 & w/ visual \& physics  & 59.87 & \textbf{100.0} & 41.7 & 0.51 & \textbf{2.03} & 0.86 & 2.70 & 7.71 & 54.66 & \textbf{1.55} & 15.27 & 0.689 \\
 & w/ visual \& physics  \& task  & \textbf{70.49} & \textbf{100.0} & \textbf{66.7} & \textbf{0.77} & 2.71 & 1.06 & 3.30 & \textbf{6.89} & \textbf{34.36} & 1.59 & \textbf{17.15} & \textbf{0.736} \\
\bottomrule
\end{tabular}%
}
\end{table*}

%% file: sec/5_conclusion_discussion.tex
\section{Conclusion}
We presented \texttt{ExecWorld}, an agentic framework for constructing simulation-ready worlds and executable manipulation policies from embodied manipulation videos. Through an execution-feedback-refinement loop, quantified feedback on visual consistency, physical validity, and task constraints provides concrete evidence for the agent to reassess its modeling hypotheses and revise its modeling decisions, guiding iterative world refinement.
Experiments on Video2World  shows that our design substantially improves world modelling quality, with strong gains in execution dynamics and task success. These results support execution-based structured and quantified feedback as an effective basis for reliable, task-grounded real-to-sim world modelling.

\section*{LLM Usage Statement}

LLM chatbots and agents, including Kimi K3 with Kimi-Code and ChatGPT/codex, were used to assist with manuscript organization, language editing, code development and debugging. The research pipeline incorporates GPT-6 Astra for agentic world construction and policy generation, as described in the Method and Experiments sections. The authors take full responsibility for the content and results of this work.

%% file: sec/X_suppl.tex
\clearpage
\maketitlesupplementary

\renewcommand{\thesection}{\Alph{section}}
\renewcommand{\thetable}{\Alph{table}}
\renewcommand{\thefigure}{\Alph{figure}}
\renewcommand{\theHsection}{supp.\Alph{section}}
\renewcommand{\theHfigure}{supp.\Alph{figure}}
\renewcommand{\theHtable}{supp.\Alph{table}}
\setcounter{section}{0}
\setcounter{figure}{0}
\setcounter{table}{0}

\input{supp_figs/feedback_table}

\input{supp_figs/feedback_table_task}

\noindent The supplementary material is organized as follows:
\begin{itemize}[
    label={},
    leftmargin=0pt,
    labelsep=0pt,
    itemsep=0.5em,
    topsep=0.3em,
    parsep=0pt,
    partopsep=0pt
]
    \item \textbf{Sec.~\ref{sec:supp_method}: Additional Method Details.}
    \begin{itemize}[
        label=--,
        leftmargin=1.3em,
        itemsep=0.2em,
        topsep=0.2em,
        parsep=0pt,
        labelsep=0.4em,
        partopsep=0pt
    ]
        \item Sec.~\ref{sec:supp_scene_assets} details scene asset construction, including separating foreground from background, estimating camera parameters, modeling geometry and appearance, and constructing collision proxies.

        \item Sec.~\ref{sec:supp_robot} describes how robot URDFs and predefined physical parameters are provided to the agent, and how the agent configures the robot for each task instance.

        \item Sec.~\ref{sec:supp_feedback_structure} specifies the structure of visual consistency, physical validity, and task-constraint feedback.

        \item Sec.~\ref{sec:supp_refinement} describes the details of world and policy refinement cycles, including version selection and stopping criteria.
    \end{itemize}

    \item \textbf{Sec.~\ref{sec:supp_subset}: V2W-18 Subset Selection.}
    This section describes V2W-18 selection and its partition into
    \textit{Easy} and \textit{Hard} subsets.

    \item \textbf{Sec.~\ref{sec:supp_behavior}: Feedback-Driven Agent Behavior.}
    \begin{itemize}[
        label=--,
        leftmargin=1.3em,
        itemsep=0.2em,
        topsep=0.2em,
        parsep=0pt,
        labelsep=0.4em,
        partopsep=0pt
    ]
        \item Sec.~\ref{sec:supp_trajectories} analyzes feedback and revision patterns in agent trajectories.

        \item Sec.~\ref{sec:supp_issue_resolution} reports the distribution and final resolution status of execution issues.

        \item Sec.~\ref{sec:supp_feedback_ablations} compares inspection, execution, and revision behavior under feedback ablations.

        \item Sec.~\ref{sec:supp_costs} analyzes API costs across methods and feedback ablations.
    \end{itemize}
\end{itemize}

\section{Additional Method Details}
\label{sec:supp_method}

\subsection{Scene Asset Construction}
\label{sec:supp_scene_assets}

We provide further details on the world construction process introduced in Sec.~3.2.

\noindent\textbf{Foreground and background.}
We treat objects and supporting surfaces within the robot's reachable workspace as foreground and explicitly reconstruct them, while representing the background as an image plane positioned behind the foreground objects within the camera's view frustum. During construction of the scene tree $\mathcal{T}_S$, the agent is instructed to identify and separate foreground objects and supporting surfaces from the background using visual reasoning with assistance from SAM2~\cite{ravi2025sam}.

\noindent\textbf{Camera parameters.}
Camera intrinsics are initialized by combining estimates from Depth Anything 3~\cite{lin2025depth} with the agent's visual estimates. For videos captured by moving cameras, the camera extrinsics estimated by Depth Anything 3 are applied in Blender and Isaac Sim to reproduce camera motion. The agent compares rendered frames with their corresponding input frames and further refines the camera parameters as needed.

\noindent\textbf{Object asset construction.}
To construct the foreground scene $S$ from the scene tree $\mathcal{T}_S$ and input frames, the agent interactively employs SAM2~\cite{ravi2025sam} to extract a segmented object image for each individual object in $\mathcal{T}_S$.
The agent can then use the Blender MCP interface to construct part-level 3D assets with mesh geometries, materials, textures, and articulation structures using Python scripts for Blender, invoke TRELLIS~\cite{xiang2025structured} for image-conditioned mesh generation, or construct assets by specifying 3D voxel occupancy grids following the voxel-based modeling procedure of PhysX-Anything~\cite{cao2026physx} and then decoding them using TRELLIS.

\noindent\textbf{Appearance modeling.}
The agent uses image crops from the input frames together with scripts to construct object textures and background imagery, preserving complex object appearances across their observed surfaces. This design aims to improve both scene-level and instance-level visual fidelity, supporting downstream data synthesis and policy evaluation. The overall improvement in visual fidelity is reflected in the higher PSNR reported in Table~2. The agent also reconstructs explicit light sources by reasoning from visual cues in the input frames.

\noindent\textbf{Collision proxies.}
For physical contact simulation, PhysX uses collision proxies rather than visual meshes. By default, each object's collision proxy comprises convex hulls computed from its existing mesh parts. Since convex hulls fill concavities, the agent can further refine this representation by explicitly partitioning mesh parts, applying the convex decomposition described in Sec.~3.2, or constructing custom proxies to preserve task-critical geometric features. Proxy geometry in occluded or visually underconstrained regions is treated as a modeling hypothesis $h_j$ and subsequently examined through task execution. Table~\ref{tab:task_conditions} illustrates such revisions for the socket openings of a charger and the handle of a spoon.

\begin{figure}
  \centering
  \includegraphics[width=0.99\linewidth]{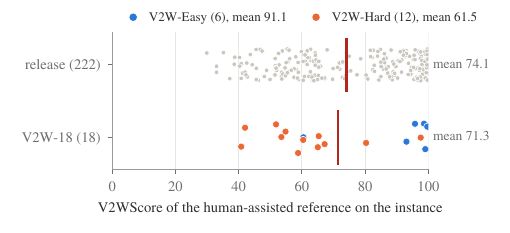}
  \vspace{-5mm}
  \caption{\textbf{HAR score distributions for V2W-18 selection.} We show the V2WScore of the human-assisted reference for the 222-instance Video2World release and the selected V2W-18 subset.}
  \vspace{-5mm}
  \label{fig:subset_selection}
\end{figure}

\begin{figure*}
  \centering
  \includegraphics[width=0.99\linewidth]{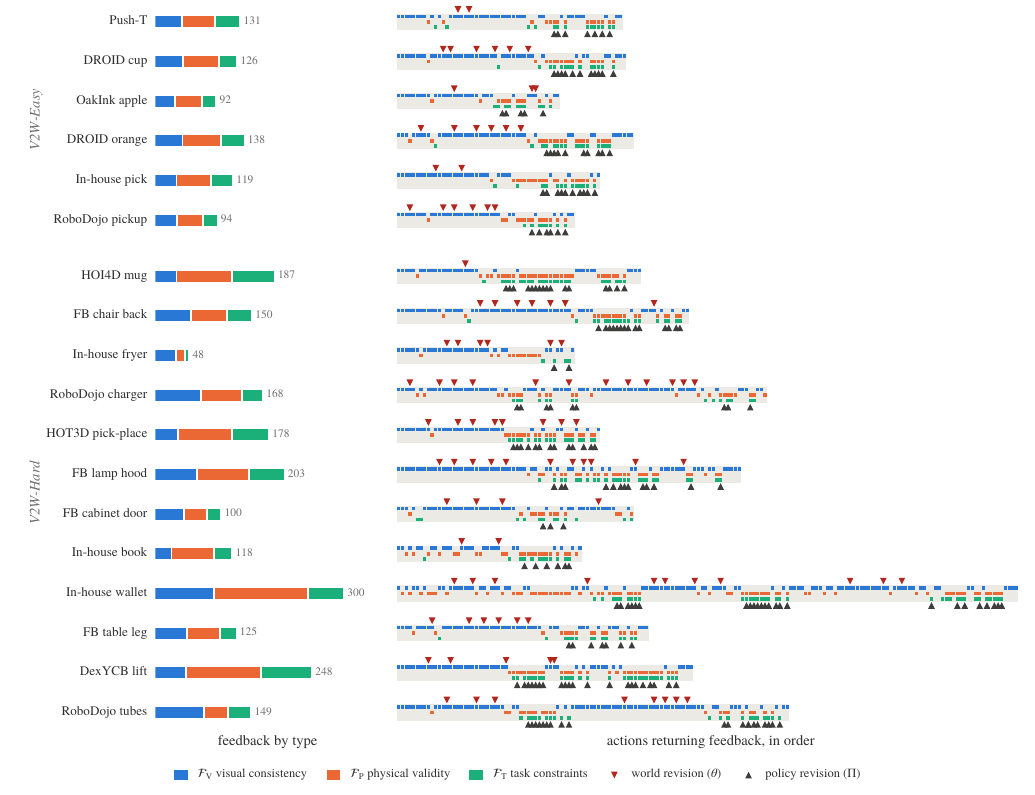}
  \vspace{-2mm}
  \caption{\textbf{Agent trajectories on V2W-18.} \textit{Left:} feedback item counts by type. \textit{Right:} actions returning feedback in chronological order.}
  \vspace{-4mm}
  \label{fig:agent_trajectory}
\end{figure*}

\subsection{Robot Asset Preparation and Configuration}
\label{sec:supp_robot}

We collect commonly used robot assets with reference to Open-X-Embodiment~\cite{o2024open} and Video2World~\cite{tang2026video2world}. For each robot, we compile its URDF, physical limits, and other configuration parameters provided by its user manual or Video2World metadata into a robot-specific skill.

Given an input video, the agent selects and configures the robot shown in the demonstration or specified by the user. For evaluation on Video2World, we assign the designated robot to each task family following the official benchmark protocol.

\subsection{Execution Feedback Structure}
\label{sec:supp_feedback_structure}

Table~\ref{tab:feedback_items} summarizes the feedback items for visual consistency and physical validity, including their assessment criteria, representative examples, and data schemas, as implemented in the harness. Each feedback item identifies the relevant object or robot joint and provides, where applicable, the execution timestep $t$, measured value, threshold, and assessment outcome, rather than reporting a binary result alone. Table~\ref{tab:symbols} lists the symbols used in the criteria, where $a$ indexes the relevant joint or robot body.
In contrast, task constraints are specific to each manipulation task and the associated modeling hypotheses. The agent formulates task-specific functional conditions $(g_j, \mathcal{B}_j)$ and evaluates the relevant physical safety constraints, as described in Sec.~3.3. Table~\ref{tab:task_conditions} presents representative examples of these constraints and their associated modeling hypotheses.

\subsection{Feedback-Driven Refinement}
\label{sec:supp_refinement}

Upon receiving feedback, the agent identifies revision targets in the current world and its associated policies. While the harness leaves revision decisions to the agent, prompt-based guidance encourages targeted and incremental changes supported by the available evidence, with previous versions retained. In particular, the agent is encouraged to revise the world and policies separately to facilitate attribution of changes in subsequent execution outcomes.

During task execution and refinement, the agent can directly revise object poses, collision proxies, object mass and friction parameters, articulation properties, robot base poses, and initial joint configurations. More substantial changes, such as modifying object geometries or adding and removing scene objects, require revisiting the static world modeling process. Each world revision is versioned, followed by re-rendering from all input viewpoints and reassessing visual consistency.

After each revision, the agent compares the updated measurements with those of previous versions. If three consecutive revisions yield only marginal improvements in the targeted measurements (e.g., less than 0.02 improvement in foreground IoU for visual alignment), the agent stops further attempts on the current revision target. It selects a version from the retained revision history based on the recorded feedback and documents any unresolved discrepancies. The agent may also terminate the revision process earlier.

\begin{figure*}
  \centering
  \includegraphics[width=0.99\linewidth]{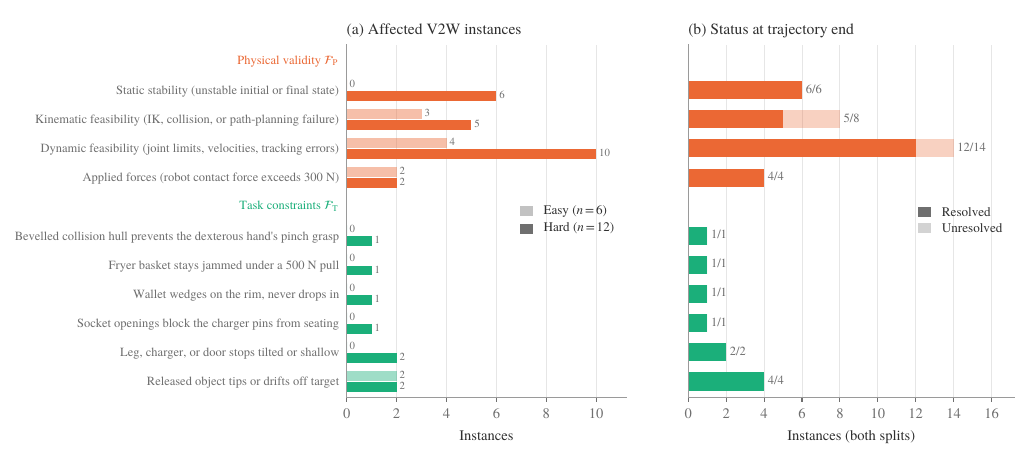}
  \vspace{-6mm}
  \caption{\textbf{Distribution and resolution of execution issues on V2W-18.} Issues correspond to unmet physical or task conditions reported through execution feedback. \textbf{(a)} Number of instances with at least one reported issue in each displayed category, shown separately for \textit{Easy} and \textit{Hard}. \textbf{(b)} Resolution status at the end of each agent trajectory, aggregated across both splits. An instance may contribute to multiple categories. An issue is considered resolved when its condition is satisfied upon re-evaluation of the retained world and policy.}
  \label{fig:feedback_revision}
\end{figure*}

\section{V2W-18 Subset Selection}
\label{sec:supp_subset}

Due to the computational cost of repeated agentic runs on the full Video2World benchmark, we construct an 18-instance subset, V2W-18. The selection aims to ensure broad coverage of data sources, robot embodiments, manipulation tasks, and difficulty levels, using the V2WScore of the human-assisted reference (V2W-HAR) as a proxy for task difficulty. We randomly sample instances subject to these coverage requirements, as illustrated in Fig.~\ref{fig:subset_selection}. The resulting subset spans 16 task families across all nine data sources. We further manually partition V2W-18 according to scene and manipulation complexity into an \textit{Easy} subset of six instances and a \textit{Hard} subset of twelve instances, with mean V2W-HAR scores of 91.1 and 61.5, respectively.

\begin{figure*}
  \centering
  \includegraphics[width=0.99\linewidth]{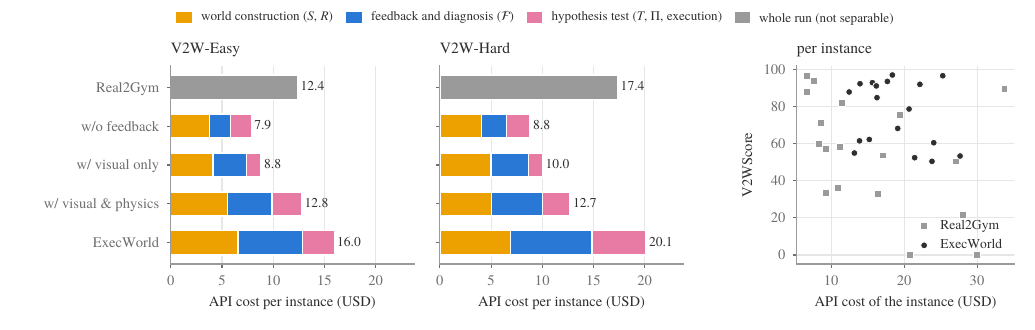}
  \vspace{-2mm}
  \caption{\textbf{API costs on V2W-18.} \textit{Left and middle:} mean per-instance costs in USD on \textit{Easy} and \textit{Hard}, respectively, at API list prices. Gray bars show the total cost of Real2Gym. \textit{Right:} per-instance API cost versus V2WScore for \texttt{ExecWorld} and Real2Gym.}
  \label{fig:cost}
\end{figure*}

\input{supp_figs/feedback_table_symbols}

\section{Feedback-Driven Agent Behavior}
\label{sec:supp_behavior}

\subsection{Agent Trajectory Analysis}
\label{sec:supp_trajectories}

Fig.~\ref{fig:agent_trajectory} visualizes the feedback received and revision decisions made by the agent across all V2W-18 instances in chronological order. Each trajectory contains 427 agent actions on average. Policy revisions tend to occur in clusters, consistent with the harness guidance to revise and evaluate the world and policies separately.

The three types of feedback occur with roughly comparable frequencies across the evaluation instances but exhibit distinct temporal distributions. Approximately 73\% of visual consistency feedback $\mathcal{F}_{\mathrm{V}}$ is received before the first policy execution, primarily guiding static world refinement, whereas 95\% of physical validity and task-constraint feedback ($\mathcal{F}_{\mathrm{P}}$ and $\mathcal{F}_{\mathrm{T}}$) is received during task execution and informs subsequent refinement.

Compared with \textit{Hard} instances, \textit{Easy} instances require fewer agent actions, revisions, and world-policy refinement cycles to achieve higher V2WScore. Physical validity and task-constraint feedback on \textit{Easy} primarily guides policy revisions, as simple pick-and-place tasks typically require accurate grasping and placement rather than substantial revisions to asset properties. In contrast, these two feedback types more frequently inform both world and policy revisions on \textit{Hard}.
We manually analyze 15 world revisions across seven \mbox{V2W-\textit{Hard}} instances to identify their targets and the feedback informing them. Eleven target asset properties, including six changes to geometry, three to collision proxies, and two to mass or friction. Three further revisions adjust robot configurations, and one changes the spatial configuration. Twelve of these revisions are guided by $\mathcal{F}_{\mathrm{P}}$ or $\mathcal{F}_{\mathrm{T}}$, and three by $\mathcal{F}_{\mathrm{V}}$ alone.

\subsection{Execution Issues and Their Resolution}
\label{sec:supp_issue_resolution}

Fig.~\ref{fig:feedback_revision} summarizes the issues reported through execution feedback on V2W-18 and their final resolution status. We exclude visual consistency feedback $\mathcal{F}_{\mathrm{V}}$, which provides measurements without predefined pass/fail criteria. These reports identify unmet physical or task conditions, as illustrated by the checks and examples in Tables~\ref{tab:feedback_items} and~\ref{tab:task_conditions}.

Fig.~\ref{fig:feedback_revision}(a) counts instances with at least one reported issue in each category, separately for \textit{Easy} and \textit{Hard}. Dynamic feasibility issues are reported in the largest number of instances in both splits. Static instability is reported only on \textit{Hard}; among the displayed task categories, only issues involving the placement of released objects occur in both splits.

Fig.~\ref{fig:feedback_revision}(b) summarizes the status of these issues at the end of each agent trajectory. A reported issue is considered resolved when the corresponding condition is satisfied upon re-evaluation of the retained world and policy. All reported cases of static instability and excessive contact force, together with those in the displayed task categories, are resolved. Kinematic and dynamic feasibility issues remain unresolved in three of eight and two of fourteen instances, respectively.

\subsection{Agent Behavior under Feedback Ablations}
\label{sec:supp_feedback_ablations}

Fig.~5 of the main paper compares agent behavior under feedback ablations on V2W-18. Without harness-derived feedback, the agent's self-initiated inspections of raw simulation records yield 16.6 items per instance on average (gray bar in Fig.~5(a)).

With visual feedback alone, the agent averages 4.7 policy executions per instance, all recorded rollouts. With both visual and physical feedback, it averages 23.6 executions per instance, comprising 2.8 recorded rollouts and 20.8 unrendered policy trials. This pattern suggests that physical feedback encourages continued execution-based testing during refinement.

The variants also differ in how the agent revises the world. Without harness-derived feedback, the agent continues to revise its policies, but we observe no world revisions. With visual feedback alone, all world revisions occur before the first policy execution. With both visual and physical feedback, the agent also revises the world between policy executions. Together, these observations suggest that execution feedback helps the agent translate evidence from policy execution into revisions of the modeled world.

\subsection{Inference Cost Analysis}
\label{sec:supp_costs}

Fig.~\ref{fig:cost} reports per-instance API costs on V2W-18 at list prices. \texttt{ExecWorld} costs an average of \$16.0 on \textit{Easy} and \$20.1 on \textit{Hard}, compared with \$12.4 and \$17.4 for Real2Gym, respectively. Costs decrease as feedback components are progressively removed in the ablated variants.

Averaged over the 18 instances, \texttt{ExecWorld} spends \$6.8 on world construction, \$7.4 on feedback acquisition and diagnosis, and \$4.5 on task and policy generation and execution. The corresponding costs for the variant without harness-derived feedback are \$4.0, \$2.3, and \$2.2, respectively. Feedback acquisition and diagnosis account for approximately half of the additional cost relative to this variant.

%% file: supp_figs/feedback_table.tex
\begin{table*}[t]
\centering\scriptsize
\caption{\textbf{Visual consistency and physical validity feedback.} We summarize visual consistency measurements and physical validity checks, together with representative examples and returned signals. Examples include log excerpts, summaries of returned records, and diagnostic message templates. Symbol definitions are provided in Table~\ref{tab:symbols}.}
\setlength{\tabcolsep}{3pt}
\providecommand{\fbq}{}\renewcommand{\fbq}[1]{{\fontfamily{cmtt}\fontsize{6}{7.2}\selectfont #1}}
\providecommand{\fblead}{}\renewcommand{\fblead}{\setlength{\baselineskip}{7.2pt}}
\begin{tabularx}{\linewidth}{@{}>{\raggedright\arraybackslash}p{0.11\linewidth}>{\raggedright\arraybackslash}p{0.25\linewidth}>{\raggedright\arraybackslash\fblead}X>{\raggedright\arraybackslash\fblead}p{0.29\linewidth}@{}}
\toprule
Feedback item & Measurements / assessment rules & Example from a run & Returned signals \\
\midrule
\multicolumn{4}{c}{\textbf{Visual consistency} $\mathcal{F}_{\mathrm{V}}$} \\
\midrule
Instance-level consistency & $\mathrm{IoU}(m_i^{\mathcal{E}}, m_i^{o})>0$, $\;\mathrm{IoU}_{\mathrm{box}}$, $\;|m_i^{\mathcal{E}}|/|m_i^{o}|$, $\;\lVert c_i^{\mathcal{E}}-c_i^{o}\rVert$, $\;F_1^{\partial}$ at 3 px & [OakInk apple] \fbq{foreground iou 0.876, bbox\_iou 0.994, area\_ratio 1.010, boundary\_f1 0.744; manipulated\_object: iou 0.926, centroid\_distance\_normalized 0.0008} & \fbq{foreground\{iou, bbox\_iou, area\_ratio, centroid\_distance\_normalized, boundary\_f1\}}, \fbq{focus\_instances\{id: iou, area\_ratio, ..\}}, \fbq{mean\_instance\_iou, missing\_in\_render[]}, \fbq{panel} (image) \\
\specialrule{0.2pt}{1.5pt}{1.5pt}
Depth consistency & $s=\mathrm{median}\,d^{\mathcal{E}}/d^{o}$\newline $\Delta d_i=\mathrm{median}_{u\in m_i^{\mathcal{E}}\cap m_i^{o}}$\newline $\quad\big(d^{\mathcal{E}}(u)-s\,d^{o}(u)\big)$\newline $\mathrm{mean}\,|d^{\mathcal{E}}-s\,d^{o}|$ & [In-house book, experimental run] \fbq{bin\_far: depth\_offset\_m 0.3143}, \fbq{target: depth\_offset\_m -0.0494}; \fbq{alignment: scale 0.695, noise\_m 0.0601} & \fbq{alignment\{scale, ratio\_quartiles, noise\_m\}}, \fbq{instances\{id: depth\_offset\_m, abs\_depth\_diff\_m, rendered\_depth\_m, observed\_depth\_m, pixels\}}, \fbq{image} \\
\specialrule{0.2pt}{1.5pt}{1.5pt}
Consistency after a world revision & $\Delta\mathrm{IoU}=\mathrm{IoU}(\theta_{k+1})-\mathrm{IoU}(\theta_k)$ & [DexYCB lift, version 2.1] \fbq{mean\_instance\_iou 0.662, change\_mean\_instance\_iou -0.075} & \fbq{version, foreground\_iou, mean\_instance\_iou, change\_foreground\_iou, change\_mean\_instance\_iou, missing\_in\_render[]} \\
\specialrule{0.2pt}{1.5pt}{1.5pt}
Object pose change & $\lVert\Delta p_b\rVert>1$ mm $\vee$ $\angle\Delta R_b>0.5^\circ$:\newline $\lVert\Delta p_b\rVert$, $\Delta z_b$, $\angle\Delta R_b$, $p_b(t_{\mathrm{end}})$ & [DROID cup] \fbq{\char34{}/\allowbreak{}World/\allowbreak{}cup\char34{}: \{\char34{}displacement\_m\char34{}: 0.1244, \char34{}height\_change\_m\char34{}: 0.1243, \char34{}rotation\_deg\char34{}: 16.21, \char34{}final\_position\char34{}: [0.5907, 0.3081, 0.1793]\}} & \fbq{moved\{body: displacement\_m, height\_change\_m, rotation\_deg, final\_position\}} \\
\specialrule{0.2pt}{1.5pt}{1.5pt}
Observability of dimensions & dimension $\ell$ weak $\iff$\newline $\max_{c}\lVert \pi_c(1.25\,\ell)-\pi_c(\ell)\rVert < 2$ px & [DROID cup] \fbq{segment cup\_wall\_thickness, length\_m 0.00209, px\_for\_relative\_change 0.30} & \fbq{weak[]\{view, object, axis $|$ segment, length\_m, px\_for\_relative\_change\}} \\
\specialrule{0.2pt}{1.5pt}{1.5pt}
Image inspection & none (judged by the agent) & [RoboDojo tubes] The inserted tube ends 8 px higher than in the video. & image pair: rendering of $\theta$ or rollout frame, observed frame \\
\midrule
\multicolumn{4}{c}{\textbf{Physical validity} $\mathcal{F}_{\mathrm{P}}$} \\
\midrule
Static stability & from $s_0$ with $\hat q_t^a=\hat q_0^a$, at $t_{\mathrm{s}}=1$ s:\newline $\max_b\lVert p_b(t_{\mathrm{s}})-p_b(0)\rVert\le 2$ cm\newline $\wedge$ $\max_b\lVert\dot p_b(t_{\mathrm{s}})\rVert\le 0.01$ m/s\newline $\wedge$ $\max_{a\notin\mathrm{fingers}} e_{t_{\mathrm{s}}}^{track}(a)\le 0.05$ rad & [DROID cup] \fbq{displacement\_m /\allowbreak{}World/\allowbreak{}cup 2.0e-07}: met. Not raised on V2W-18. Form: \fbq{$\langle$body$\rangle$: settled $\langle$d$\rangle$ m, allowed 0.02 m}. & \fbq{status, displacement\_m\{body\}, final\_speed\_m\_s\{body\}, joint\_tracking\_error\_rad\{joint\}, failures[]} \\
\specialrule{0.2pt}{1.5pt}{1.5pt}
Initial grasp & $t\in[0,0.5]$ s, $a\in\{\mathrm{L},\mathrm{R}\}$\newline $\Pr_t[\min_a f_t^{a,\mathrm{obj}}>0.5\,\mathrm{N}]\ge 0.8$\newline $\max_t\lVert\Delta p^{\mathrm{hand}}_{\mathrm{obj}}\rVert\le 0.5$ cm\newline $\max_t\angle\Delta R^{\mathrm{hand}}_{\mathrm{obj}}\le 5^\circ$ & [In-house wallet] \fbq{force\_close: No stable two-sided target force; revise the candidate grasp pose or allow more closing time.} \fbq{finger\_forces\_N [0.0, 0.0], peak\_target\_force\_N 0.82} & \fbq{status, failure\_stage, finger\_forces\_N, peak\_target\_force\_N, shift\_from\_proposed\_in\_hand\_cm, issues[]} \\
\specialrule{0.2pt}{1.5pt}{1.5pt}
Kinematic feasibility & $\exists\,q\in\mathrm{IK}(T^{\ast})$ collision-free, and a collision-free path $q_0\rightsquigarrow q$ found within $t_{\max}$ & [OakInk apple] \fbq{The goal pose is within reach, but every arm configuration that puts the hand there collides with the scene or the robot itself. It collides with: /\allowbreak{}World/\allowbreak{}plate\_center/\allowbreak{}porcelain\_001.} & \fbq{success, diagnosis} $\in$ {\fbq{out\_of\_reach}, \fbq{blocked}, \fbq{path}}, \fbq{blocked\_by[], reason, solve\_s} \\
\specialrule{0.2pt}{1.5pt}{1.5pt}
Joint limits & $\max_{t,a} j_t^{\text{limit}}(a)\le 10^{-3}$ rad & [DROID cup] \fbq{right\_inner\_finger\_joint 357.1 mrad past its limit at 6.80 s.} & \fbq{status, value, limit, joint, time\_s} \\
\specialrule{0.2pt}{1.5pt}{1.5pt}
Joint velocities & $\max_{t,a}\big(|v_t^a|/v_{\max}^a\big)\le 1.02$ & [DROID cup] \fbq{left\_outer\_knuckle\_joint reached 1.74x its URDF speed at 3.03 s: slow the motion down; the audit reports this.} & \fbq{status, value, limit, joint, time\_s} \\
\specialrule{0.2pt}{1.5pt}{1.5pt}
Tracking errors & $\max_{t,\,a\notin\mathrm{fingers}} e_t^{track}(a)\le 0.3$ rad & [DROID cup] \fbq{right\_outer\_knuckle\_joint 0.74 rad from its target at 3.33 s: the robot is probably hitting itself or something else, or moving too fast. Plan the path instead of interpolating joints.} & \fbq{status, value, limit, joint, time\_s} \\
\specialrule{0.2pt}{1.5pt}{1.5pt}
Applied forces & $\max_{t,\,a\in\mathrm{robot}}\lVert f_t^a\rVert\le 300$ N & [In-house pick] \fbq{gripper\_l\_outer\_link4 pressed with 982 N at 0.50 s: a collision, or a grasp crushing the object.} & \fbq{status, value, limit, body, time\_s} \\
\specialrule{0.2pt}{1.5pt}{1.5pt}
Pre-demo object motion & $\max_{t\le t_0}\lVert p_{\mathrm{obj}}(t)-p_{\mathrm{obj}}(0)\rVert\le 1.5$ cm & Not raised on V2W-18. Form: \fbq{$\langle$object$\rangle$ moved $\langle$d$\rangle$ cm before the demonstration began (by $\langle$t$\rangle$ s): the robot touched it during the prelude.} & \fbq{status, value, limit, object} \\
\specialrule{0.2pt}{1.5pt}{1.5pt}
Final resting state & on $[t_{\mathrm{end}}-0.2\,\mathrm{s},\,t_{\mathrm{end}}]$:\newline $\max_b\big(\lVert\Delta p_b\rVert+0.1\,\mathrm{m}\cdot\angle\Delta R_b\big)/\Delta t$\newline $\quad<0.02$ m/s & [DexYCB lift] \fbq{/\allowbreak{}World/\allowbreak{}tuna\_can still moves at 0.374 m/\allowbreak{}s at the end: the scene is not at rest, so a task success does not count.} & \fbq{status, value, limit, object} \\
\specialrule{0.2pt}{1.5pt}{1.5pt}
Gripper closure heuristic & no gripper joint $a$ satisfies both\newline $e_t^{track}(a)<1.5\times10^{-4}$ rad and\newline $q_{\min}^a+0.05<q_t^a<q_{\max}^a-0.05$\newline for a continuous interval of at least 1 s & [In-house wallet] \fbq{Gripper resting partly open near its target (idx41\_gripper\_l\_outer\_joint1 0.0-2.0 s): grip pressure may be low.} & \fbq{status, spans[]\{joint, from\_s, to\_s\}} \\
\specialrule{0.2pt}{1.5pt}{1.5pt}
Finite joint state & $|q_t^a|,\,|v_t^a|<\infty\;\;\forall t,a$ & Not raised on V2W-18. Form: \fbq{Non-finite joint state at $\langle$t$\rangle$ s ($\langle$joint$\rangle$).} & \fbq{status}, joint and time in \fbq{message} \\
\bottomrule
\end{tabularx}
\label{tab:feedback_items}
\end{table*}

%% file: supp_figs/feedback_table_task.tex
\begin{table*}[t]
\centering\scriptsize
\caption{\textbf{Examples of task-constraint feedback and subsequent revisions.} Each row relates a modeling hypothesis to its instance-specific conditions, recorded execution feedback, and the world or policy revision that followed. In the measurement column, monospaced text quotes run logs, while regular text summarizes the recorded observations.}
\vspace{-2mm}
\setlength{\tabcolsep}{3pt}
\providecommand{\fbq}{}\renewcommand{\fbq}[1]{{\fontfamily{cmtt}\fontsize{6}{7.2}\selectfont #1}}
\providecommand{\fblead}{}\renewcommand{\fblead}{\setlength{\baselineskip}{7.2pt}}
\begin{tabularx}{\linewidth}{@{}>{\raggedright\arraybackslash}p{0.17\linewidth}>{\raggedright\arraybackslash}p{0.25\linewidth}>{\raggedright\arraybackslash\fblead}X>{\raggedright\arraybackslash}p{0.25\linewidth}@{}}
\toprule
Hypothesis under test & Constraint function $r_j=g_j(\tau_i)\in\mathcal{B}_j$ & Measured in a run ($r_j\notin\mathcal{B}_j$) & Revision that followed \\
\midrule

The charger pins should seat in the socket openings.
& pin depth $\ge 15$ mm\newline $\wedge$ $|\mathrm{seating\ gap}|\le 1.5$ mm\newline $\wedge$ upright error $<10^\circ$
& [RoboDojo charger] \fbq{\{\char34{}lift\_height\char34{}: 0.0998, \char34{}upright\_error\_deg\char34{}: 93.2, \char34{}success\char34{}: false\}}; the body stays 11 mm above its seated height.
& Asset properties (collision proxy): the socket openings are rotated by 90$^\circ$. \\

\specialrule{0.2pt}{1.5pt}{1.5pt}

The basket should slide out of the fryer housing when pulled.
& $\Delta x_{\mathrm{basket}}\ge 8$ cm\newline $\wedge$ two-sided pad contact $\ge 0.2$ s
& [In-house fryer] Both pads press with about 500 N while the basket moves less than 1 mm.
& Asset properties (geometry): the housing cavity is widened by 8 mm per side. \\

\specialrule{0.2pt}{1.5pt}{1.5pt}

The bores of the chair back should fit over the seat pins.
& before execution:\newline $|w_{\mathrm{bore}}-w_{\mathrm{pin}}|\le 2\,(r_{\mathrm{bore}}-r_{\mathrm{pin}})$
& [FB chair back] \fbq{scaled bore semiaxes 6.0/\allowbreak{}5.76mm vs thread semiaxes 6.91/\allowbreak{}6.18mm, so radial clearance is negative. Bore spacing 80.64mm vs post 73.84mm}
& Asset properties (geometry): the spacing between the seat pins is increased by 7 mm. \\

\specialrule{0.2pt}{1.5pt}{1.5pt}

The dexterous hand should lift the spoon by pinching its handle.
& $\Delta z_{\mathrm{head}}\ge 4$ cm\newline $\wedge$ $f_{t_{\mathrm{end}}}^{a,\mathrm{obj}}\ge 0.1\,\mathrm{N}$\newline for both $a\in\{\mathrm{thumb},\mathrm{index}\}$
& [HOT3D pick-place] The fingertips close on the handle, the contact normals point upward, the spoon is not lifted.
& Asset properties (collision proxy): the bevelled hull of the handle is replaced by a flat box. \\

\specialrule{0.2pt}{1.5pt}{1.5pt}

The wallet should clear the rim and drop into the receiver.
& wallet centre $(x,y,z)$ in the receiver frame at $t_{\mathrm{end}}$:\newline $|x|\le 62$, $|y|\le 123$, $5\le z\le 293$ mm
& [In-house wallet] \fbq{\{\char34{}completed\_insert\_sequence\char34{}: true, \char34{}terminal\_inside\char34{}: false\}}; the wallet rests 10.5 mm above the containment region with 748 N of contact.
& Asset properties (geometry): the mouth of the receiver and the shape of the wallet are revised. \\

\specialrule{0.2pt}{1.5pt}{1.5pt}

The leg, charger, or door should be fully engaged and aligned after insertion.
& pin engagement $\ge 1$ mm\newline $\wedge$ pin error $\le 0.8$ mm ($y$), $\le 1$ mm ($z$)\newline $\wedge$ panel margins $\ge -0.2$ mm
& [FB cabinet door] \fbq{\{\char34{}success\char34{}: false, \char34{}pin\_engagement\_m\char34{}: -0.0, \char34{}pin\_z\_error\_m\char34{}: 0.0056, \char34{}orientation\_error\_deg\char34{}: 4.54\}}
& Manipulation policy: the door is levelled above the slot and lowered vertically at low speed; cabinet and conditions unchanged. \\

\specialrule{0.2pt}{1.5pt}{1.5pt}

The released object should come to rest inside the target region.
& lift $>4$ cm\newline $\wedge$ footprint margin $\ge 0$\newline $\wedge$ $|z_{\mathrm{bottom}}-5\,\mathrm{cm}|<3$ mm\newline $\wedge$ speed $<0.02$ m/s
& [DROID orange] \fbq{\{\char34{}success\char34{}: false, \char34{}max\_lift\_m\char34{}: 0.083, \char34{}footprint\_margin\_m\char34{}: -0.0002, \char34{}speed\_m\_s\char34{}: 0.0\}}
& Manipulation policy: the grasp pose is adjusted and the policy is executed again (margin $+0.7$ mm); world unchanged. \\

\bottomrule
\end{tabularx}
\label{tab:task_conditions}
\vspace{-4mm}
\end{table*}

%% file: supp_figs/feedback_table_symbols.tex
\begin{table*}[t]
\centering\scriptsize
\caption{Notation for the execution signals in Sec.~3.3 of the main paper and the criteria in Tables~\ref{tab:feedback_items} and~\ref{tab:task_conditions}.}
\vspace{-2mm}
\setlength{\tabcolsep}{3pt}
\renewcommand{\arraystretch}{1.15}
\begin{tabularx}{\linewidth}{
    @{}
    >{\raggedright\arraybackslash}p{0.13\linewidth}
    >{\raggedright\arraybackslash}X
    @{\hspace{2em}}
    >{\raggedright\arraybackslash}p{0.13\linewidth}
    >{\raggedright\arraybackslash}X
    @{}
}
\toprule
Symbol & Meaning & Symbol & Meaning \\
\midrule

\multicolumn{2}{@{}l}{\textit{General}}
& \multicolumn{2}{@{}l}{\textit{Physical validity}} \\

$\theta_k$, $\tau_i$
& World after $k$ revisions and execution trajectory for task $t_i$, respectively
& $q_t^a$, $\hat q_t^a$
& Measured and commanded positions of joint $a$ at time $t$, respectively \\

$t$, $a$
& Sample time $t$ and index $a$ of the measured joint, body, or contact
& $q_{\min}^a$, $q_{\max}^a$
& Lower and upper position limits of joint $a$ \\

$t_{\mathrm{s}}$
& Settling duration for the initial static stability check (1 s)
& $j_t^{\text{limit}}(a)$
& Joint-limit violation $\max\{0,q_{\min}^a-q_t^a,q_t^a-q_{\max}^a\}$ \\

$t_0$, $t_{\mathrm{end}}$
& Start time of the demonstrated motion and end time of the episode, respectively
& $v_t^a$, $v_{\max}^a$
& Velocity of joint $a$ and its URDF speed limit, respectively \\

$\Pr_t[\cdot]$
& Fraction of time steps in the specified interval for which the condition holds
& $e_t^{track}(a)$
& Absolute tracking error $|q_t^a-\hat q_t^a|$ of joint $a$ \\

\multicolumn{2}{@{}l}{\textit{Visual consistency}}
& $T^{\ast}$, $\mathrm{IK}(T^{\ast})$
& Target end-effector pose and set of joint configurations realizing that pose, respectively \\

$m_i^{\mathcal{E}}$, $m_i^{o}$
& Rendered and observed masks of instance $i$, respectively
& $q_0\rightsquigarrow q$
& Joint-space path from configuration $q_0$ to configuration $q$ \\

$c_i^{\mathcal{E}}$, $c_i^{o}$
& Centroids of $m_i^{\mathcal{E}}$ and $m_i^{o}$, respectively
& $\Delta p^{\mathrm{hand}}_{\mathrm{obj}}$, $\Delta R^{\mathrm{hand}}_{\mathrm{obj}}$
& Changes in the object's position and orientation relative to the hand, respectively \\

$F_1^{\partial}$
& Boundary F1 score between rendered and observed masks, with a matching tolerance of 3 px
& $f_t^a$
& Net contact force vector acting on robot body $a$ \\

$d^{\mathcal{E}}$, $d^{o}$, $s$
& Rendered depth, depth estimated from the input image, and the scale aligning estimated depth to rendered depth, respectively
& $f_t^{a,\mathrm{obj}}$
& Contact force magnitude between finger $a$ and the target object ($\mathrm{L}$ and $\mathrm{R}$ denote the left and right fingers) \\

$\Delta d_i$
& Median signed depth residual $d^{\mathcal{E}}-s\,d^{o}$ over $m_i^{\mathcal{E}}\cap m_i^{o}$
& $I_t^a$
& Net contact impulse on body $a$ over one physics step \\

$\Delta\mathrm{IoU}$
& Change in IoU from world version $\theta_k$ to $\theta_{k+1}$
& $u_t^a$
& Penetration depth at contact $a$, obtainable from the signed contact separation \\

$\ell$, $\pi_c(\ell)$
& Object dimension and projected pixel coordinates of box corner $c$ as a function of that dimension, respectively
& \multicolumn{2}{@{}l}{\textit{Task constraints}} \\

$\Delta p_b$, $\Delta z_b$, $\Delta R_b$
& Changes in the position, height, and orientation of body $b$, respectively
& $r_j$, $\mathcal{B}_j$
& Measurement $r_j=g_j(\tau_i)$ for condition $j$ and its set of admissible values $\mathcal{B}_j$ \\

\bottomrule
\end{tabularx}
\label{tab:symbols}
\end{table*}